\pdfoutput=1
\documentclass{article}
\usepackage{iclr2027_conference,times}

\usepackage{amsmath,amsfonts,bm}

\def\eqref#1{equation~\ref{#1}}

\def\1{\bm{1}}

\DeclareMathAlphabet{\mathsfit}{\encodingdefault}{\sfdefault}{m}{sl}
\SetMathAlphabet{\mathsfit}{bold}{\encodingdefault}{\sfdefault}{bx}{n}

\usepackage{hyperref}
\usepackage{xcolor}
\usepackage[normalem]{ulem}   %
\usepackage{framed}
\definecolor{revbg}{RGB}{204,232,255}   %
\colorlet{shadecolor}{revbg}
\NewDocumentCommand{\revboxcite}{m o o m}{\mbox{\IfNoValueTF{#2}{#1{#4}}%
  {\IfNoValueTF{#3}{#1[#2]{#4}}{#1[#2][#3]{#4}}}}}
\newcommand{\revcitepbox}{\revboxcite\revcitep}
\newcommand{\revcitetbox}{\revboxcite\revcitet}
\DeclareRobustCommand{\rev}[1]{\bgroup\let\revcitep\citep\let\revcitet\citet
  \let\citep\revcitepbox\let\citet\revcitetbox
  \markoverwith{\textcolor{revbg}{\rule[-\dp\strutbox]{.2pt}{\baselineskip}}}\ULon{#1}}
\makeatletter
\expandafter\let\expandafter\revmark\csname rev \endcsname
\long\def\revpar@stop{\revpar@end}
\long\def\revpar@empty{}
\long\def\revpar@space{ }
\long\def\revpar@unnest#1\rev#2{\toks@\expandafter{\the\toks@#1}\long\def\revpar@tmp{#2}%
\ifx\revpar@tmp\revpar@stop\else\toks@\expandafter{\the\toks@#2}\expandafter\revpar@unnest\fi}
\long\def\revpar@each#1\par{\long\def\revpar@tmp{#1}%
  \ifx\revpar@tmp\revpar@stop\else
    \ifx\revpar@tmp\revpar@empty\else\ifx\revpar@tmp\revpar@space\else
      \toks@{}\revpar@unnest#1\rev\revpar@end
      {\tolerance2000 \emergencystretch2em \def\rev##1{##1}\expandafter\revmark\expandafter{\the\toks@}\par}%
    \fi\fi\expandafter\revpar@each\fi}
\long\def\revpar@grab#1\end{\revpar@each#1\par\revpar@end\par\end}

\makeatother
\usepackage{url}

\usepackage{amsmath,amssymb,amsthm}
\usepackage{booktabs}
\usepackage{graphicx}
\usepackage{array}
\newcolumntype{L}[1]{>{\raggedright\arraybackslash}p{#1}}
\graphicspath{{figures/}}
\usepackage{placeins}
\newcommand{\tablesize}{\fontsize{7.5}{9}\selectfont} %

\newtheorem{proposition}{Proposition}
\newtheorem{corollary}{Corollary}
\makeatletter
\renewenvironment{proof}[1][\proofname]{\par\pushQED{\qed}\normalfont\topsep\z@\partopsep\z@\trivlist\item[\hskip\labelsep\itshape#1\@addpunct{.}]\ignorespaces}{\popQED\endtrivlist\@endpefalse}
\makeatother
\newenvironment{eqcolumn}[1]{\begin{minipage}{#1\linewidth}\abovedisplayskip0pt\abovedisplayshortskip0pt\belowdisplayskip0pt\belowdisplayshortskip0pt}{\end{minipage}}

\newcommand{\BudgetLenetImpHighKTwentySigKept}{99.6\%}

\newcommand{\BudgetResnetLrrNTwentyWithinTwoSe}{97\%}

\newcommand{\CaseAAllSeedsControlMaxDelta}{1.85}

\newcommand{\CaseAAllSeedsGraspNinetySeedsAllSig}{2}
\newcommand{\CaseAAllSeedsGraspNinetySeedsRun}{3}

\newcommand{\CaseAAllSeedsImpHighCases}{18}

\newcommand{\CaseAAllSeedsImpHighExaDeltaHigh}{+4.83}
\newcommand{\CaseAAllSeedsImpHighExaDeltaLow}{+2.51}
\newcommand{\CaseAAllSeedsImpHighExaMagAbsMax}{0.76}
\newcommand{\CaseAAllSeedsImpHighExaMagSig}{2}
\newcommand{\CaseAAllSeedsImpHighExaNaiveHigh}{+18.07}
\newcommand{\CaseAAllSeedsImpHighExaNaiveLow}{+6.89}
\newcommand{\CaseAAllSeedsImpHighExaSignHigh}{+4.80}
\newcommand{\CaseAAllSeedsImpHighExaSignLow}{+2.45}

\newcommand{\CaseAAllSeedsImpNinetySeedsAllSig}{1}
\newcommand{\CaseAAllSeedsImpNinetySeedsRun}{3}

\newcommand{\CaseAAllSeedsPaiCells}{16}
\newcommand{\CaseAAllSeedsPaiCellsAnySeedAllSig}{3}
\newcommand{\CaseAAllSeedsPaiMaxSeedsAllSig}{2}

\newcommand{\CaseACifarAllSeedsAtFloor}{6}
\newcommand{\CaseACifarAllSeedsDeltaHigh}{+13.28}
\newcommand{\CaseACifarAllSeedsDeltaLow}{+10.75}

\newcommand{\CaseACifarAllSeedsMagLedRows}{6}

\newcommand{\CaseACifarAllSeedsNaiveHigh}{+16.07}
\newcommand{\CaseACifarAllSeedsNaiveLow}{+13.31}
\newcommand{\CaseACifarAllSeedsRows}{6}

\newcommand{\CaseACifarAllSeedsShareHigh}{+84\%}
\newcommand{\CaseACifarAllSeedsShareLow}{+81\%}
\newcommand{\CaseACifarAllSeedsSig}{6}

\newcommand{\CaseACifarAllSeedsWiringHigh}{+2.78}
\newcommand{\CaseACifarAllSeedsWiringLow}{+2.35}

\newcommand{\CaseACifarEpochs}{160}

\newcommand{\CaseACifarImpNinetyFiveExaAccMcSe}{0.21}

\newcommand{\CaseACifarImpNinetyFiveExaAccSeFull}{0.36}

\newcommand{\CaseACifarLrrAllSeedsAtFloor}{6}
\newcommand{\CaseACifarLrrAllSeedsDeltaHigh}{+18.47}
\newcommand{\CaseACifarLrrAllSeedsDeltaLow}{+11.51}

\newcommand{\CaseACifarLrrAllSeedsMagSig}{1}

\newcommand{\CaseACifarLrrAllSeedsNaiveHigh}{+18.76}
\newcommand{\CaseACifarLrrAllSeedsNaiveLow}{+11.47}
\newcommand{\CaseACifarLrrAllSeedsRows}{6}
\newcommand{\CaseACifarLrrAllSeedsSeFullMax}{0.26}
\newcommand{\CaseACifarLrrAllSeedsShareHigh}{+101\%}
\newcommand{\CaseACifarLrrAllSeedsShareLow}{+98\%}
\newcommand{\CaseACifarLrrAllSeedsSig}{6}
\newcommand{\CaseACifarLrrAllSeedsSignHigh}{+18.33}
\newcommand{\CaseACifarLrrAllSeedsSignLow}{+12.01}
\newcommand{\CaseACifarLrrAllSeedsSplitRows}{6}
\newcommand{\CaseACifarLrrAllSeedsWiringHigh}{+0.29}
\newcommand{\CaseACifarLrrAllSeedsWiringLow}{-0.16}

\newcommand{\CaseACifarNDraws}{40}
\newcommand{\CaseACifarNNulls}{40}

\newcommand{\CaseACifarNinetyAllSeedsShareHigh}{+92\%}
\newcommand{\CaseACifarNinetyAllSeedsShareLow}{+83\%}

\newcommand{\CaseACifarNinetyAllSeedsWiringHigh}{+1.27}
\newcommand{\CaseACifarNinetyAllSeedsWiringLow}{+0.96}

\newcommand{\CaseACifarNinetyEightAllSeedsMagLedRows}{3}

\newcommand{\CaseACifarNinetyEightAllSeedsMagSig}{4}

\newcommand{\CaseACifarNinetyEightAllSeedsShareHigh}{+63\%}
\newcommand{\CaseACifarNinetyEightAllSeedsShareLow}{+40\%}

\newcommand{\CaseACifarNinetyEightAllSeedsSplitRows}{6}
\newcommand{\CaseACifarNinetyEightAllSeedsWiringHigh}{+5.71}
\newcommand{\CaseACifarNinetyEightAllSeedsWiringLow}{+3.64}

\newcommand{\CaseACifarNinetySeeds}{3}
\newcommand{\CaseACifarRewindSteps}{1000}

\newcommand{\CaseACifarRewindZeroAllSeedsDeltaHigh}{+1.73}
\newcommand{\CaseACifarRewindZeroAllSeedsDeltaLow}{-0.10}

\newcommand{\CaseACifarRewindZeroAllSeedsNaiveHigh}{+3.25}
\newcommand{\CaseACifarRewindZeroAllSeedsNaiveLow}{+1.53}
\newcommand{\CaseACifarRewindZeroAllSeedsRows}{6}

\newcommand{\CaseACifarRewindZeroAllSeedsSig}{0}

\newcommand{\CaseACifarRewindZeroAllSeedsWiringHigh}{+1.81}
\newcommand{\CaseACifarRewindZeroAllSeedsWiringLow}{+1.04}

\newcommand{\CaseACifarSeeds}{3}

\newcommand{\CaseADiagMagnitudeNinetyPlacementZ}{+323.9}

\newcommand{\CaseAEpochs}{40}

\newcommand{\CaseAGraspNinetyExaAccNaive}{-0.88}

\newcommand{\CaseAGraspNinetyExaAccWiring}{+1.93}

\newcommand{\CaseAGraspNinetyExaLossNaive}{-4.70}

\newcommand{\CaseAGraspNinetyExaLossWiring}{-0.40}

\newcommand{\CaseAImpNinetyFiveExaAccNaive}{+8.00}

\newcommand{\CaseAImpNinetyFiveExaAccWiring}{+3.99}

\newcommand{\CaseAImpNinetyFiveExaLossNaive}{+7.61}

\newcommand{\CaseAImpNinetyFiveExaLossWiring}{+4.43}

\newcommand{\CaseAImpNinetyNineExaAccNaive}{+16.64}

\newcommand{\CaseAImpNinetyNineExaAccWiring}{+11.86}

\newcommand{\CaseAImpNinetyNineExaLossNaive}{+18.07}

\newcommand{\CaseAImpNinetyNineExaLossWiring}{+13.24}

\newcommand{\CaseAModGraspPermGainHigh}{0.73}
\newcommand{\CaseAModGraspPermGainLow}{0.49}

\newcommand{\CaseAModNDraws}{50}

\newcommand{\CaseAModRangeImpEightyExaAccWiringHigh}{+0.91}
\newcommand{\CaseAModRangeImpEightyExaAccWiringLow}{+0.67}

\newcommand{\CaseAModRangeImpFiftyExaAccWiringHigh}{+0.16}
\newcommand{\CaseAModRangeImpFiftyExaAccWiringLow}{+0.12}

\newcommand{\CaseAModSeeds}{3}
\newcommand{\CaseANDraws}{50}
\newcommand{\CaseANNulls}{100}

\newcommand{\CaseARangeImpNinetyFiveExaAccWiringHigh}{+4.16}
\newcommand{\CaseARangeImpNinetyFiveExaAccWiringLow}{+3.83}

\newcommand{\CaseARangeImpNinetyNineExaAccWiringHigh}{+11.86}
\newcommand{\CaseARangeImpNinetyNineExaAccWiringLow}{+10.49}

\newcommand{\CaseASeeds}{3}

\newcommand{\CaseASnipNinetyNineExaAccNaive}{+5.99}

\newcommand{\CaseASnipNinetyNineExaAccWiring}{+5.29}

\newcommand{\CaseASnipNinetyNineExaLossNaive}{+6.43}

\newcommand{\CaseASnipNinetyNineExaLossWiring}{+6.03}

\newcommand{\CaseAVarCells}{4}
\newcommand{\CaseAVarDraws}{40}
\newcommand{\CaseAVarGraspNinetyExaAccInflationLower}{4.51}
\newcommand{\CaseAVarGraspNinetyExaAccPlacementShare}{98.0\%}
\newcommand{\CaseAVarGraspNinetyExaAccZStarLower}{+8.73}
\newcommand{\CaseAVarGraspNinetyExaLossInflationLower}{5.22}
\newcommand{\CaseAVarGraspNinetyExaLossPlacementShare}{98.7\%}
\newcommand{\CaseAVarGraspNinetyExaLossZStarLower}{-2.08}

\newcommand{\CaseAVarImpNinetyFiveExaAccInflationLower}{4.49}
\newcommand{\CaseAVarImpNinetyFiveExaAccPlacementShare}{97.9\%}
\newcommand{\CaseAVarImpNinetyFiveExaAccZStarLower}{+17.91}
\newcommand{\CaseAVarImpNinetyFiveExaLossInflationLower}{3.44}
\newcommand{\CaseAVarImpNinetyFiveExaLossPlacementShare}{95.8\%}
\newcommand{\CaseAVarImpNinetyFiveExaLossZStarLower}{+15.24}

\newcommand{\CaseAVarImpNinetyNineExaAccInflationLower}{1.61}
\newcommand{\CaseAVarImpNinetyNineExaAccPlacementShare}{77.3\%}
\newcommand{\CaseAVarImpNinetyNineExaAccZStarLower}{+19.14}
\newcommand{\CaseAVarImpNinetyNineExaLossInflationLower}{1.56}
\newcommand{\CaseAVarImpNinetyNineExaLossPlacementShare}{75.5\%}
\newcommand{\CaseAVarImpNinetyNineExaLossZStarLower}{+20.60}

\newcommand{\CaseAVarSnipNinetyNineExaAccInflationLower}{1.51}
\newcommand{\CaseAVarSnipNinetyNineExaAccPlacementShare}{74.1\%}
\newcommand{\CaseAVarSnipNinetyNineExaAccZStarLower}{+8.01}
\newcommand{\CaseAVarSnipNinetyNineExaLossInflationLower}{1.42}
\newcommand{\CaseAVarSnipNinetyNineExaLossPlacementShare}{70.4\%}
\newcommand{\CaseAVarSnipNinetyNineExaLossZStarLower}{+8.56}

\newcommand{\CaseAVarTopologies}{30}

\newcommand{\CaseAVggAllSeedsMagSig}{4}

\newcommand{\CaseAVggAllSeedsRows}{6}

\newcommand{\CaseAVggAllSeedsShareHigh}{+105\%}
\newcommand{\CaseAVggAllSeedsShareLow}{+93\%}
\newcommand{\CaseAVggAllSeedsSig}{6}

\newcommand{\CaseAVggAllSeedsSplitRows}{6}
\newcommand{\CaseAVggAllSeedsWiringHigh}{+0.67}
\newcommand{\CaseAVggAllSeedsWiringLow}{-0.26}

\newcommand{\CaseAVggLrrAllSeedsMagSig}{0}

\newcommand{\CaseAVggLrrAllSeedsRows}{6}
\newcommand{\CaseAVggLrrAllSeedsSeFullMax}{0.26}
\newcommand{\CaseAVggLrrAllSeedsShareHigh}{+102\%}
\newcommand{\CaseAVggLrrAllSeedsShareLow}{+97\%}
\newcommand{\CaseAVggLrrAllSeedsSig}{6}

\newcommand{\CaseAVggLrrAllSeedsSplitRows}{6}
\newcommand{\CaseAVggLrrAllSeedsWiringHigh}{+0.20}
\newcommand{\CaseAVggLrrAllSeedsWiringLow}{-0.14}

\newcommand{\CaseAVggLrrSeeds}{3}

\newcommand{\CaseAVggRewindSteps}{1000}

\newcommand{\CaseAVggSeeds}{3}

\newcommand{\CaseCAnnealedInflationLower}{3.99}
\newcommand{\CaseCAnnealedNaive}{+3.37}
\newcommand{\CaseCAnnealedPlacementShare}{96.2\%}

\newcommand{\CaseCAnnealedWiring}{+0.77}
\newcommand{\CaseCAnnealedZStarLower}{+3.04}

\newcommand{\CaseCCohortMcAnnealedDelta}{-1.26}

\newcommand{\CaseCCohortMcAnnealedNGraphs}{100}
\newcommand{\CaseCCohortMcAnnealedNaive}{-0.25}

\newcommand{\CaseCCohortMcAnnealedPlacementShare}{94.4\%}

\newcommand{\CaseCCohortMcAnnealedSigGraphs}{22}
\newcommand{\CaseCCohortMcAnnealedWiring}{+1.00}

\newcommand{\CaseCCohortMcDegreeBoundUndefined}{2}
\newcommand{\CaseCCohortMcDegreeDelta}{-2.93}
\newcommand{\CaseCCohortMcDegreeFloored}{40}
\newcommand{\CaseCCohortMcDegreeNGraphs}{100}
\newcommand{\CaseCCohortMcDegreeNaive}{-2.73}
\newcommand{\CaseCCohortMcDegreeNaiveHigh}{-0.36}
\newcommand{\CaseCCohortMcDegreeNaiveLow}{-5.37}
\newcommand{\CaseCCohortMcDegreePlacementShare}{99.7\%}

\newcommand{\CaseCCohortMcDegreeSigGraphs}{61}
\newcommand{\CaseCCohortMcDegreeWiring}{+0.20}
\newcommand{\CaseCCohortMcDegreeWiringHigh}{+0.93}
\newcommand{\CaseCCohortMcDegreeWiringLow}{-0.34}

\newcommand{\CaseCCohortMcDegreeZStarLower}{+1.93}

\newcommand{\CaseCCohortNarmaAnnealedDelta}{+1.73}

\newcommand{\CaseCCohortNarmaAnnealedNGraphs}{100}
\newcommand{\CaseCCohortNarmaAnnealedNaive}{+2.97}

\newcommand{\CaseCCohortNarmaAnnealedPlacementShare}{95.9\%}

\newcommand{\CaseCCohortNarmaAnnealedSigGraphs}{33}
\newcommand{\CaseCCohortNarmaAnnealedWiring}{+1.24}

\newcommand{\CaseCCohortNarmaDegreeDelta}{+0.30}
\newcommand{\CaseCCohortNarmaDegreeFloored}{40}
\newcommand{\CaseCCohortNarmaDegreeNGraphs}{100}
\newcommand{\CaseCCohortNarmaDegreeNaive}{+1.05}

\newcommand{\CaseCCohortNarmaDegreePlacementShare}{99.7\%}

\newcommand{\CaseCCohortNarmaDegreeSigGraphs}{1}
\newcommand{\CaseCCohortNarmaDegreeWiring}{+0.75}

\newcommand{\CaseCDegreeFloored}{2}
\newcommand{\CaseCDegreeInflationLower}{9.83}
\newcommand{\CaseCDegreeNaive}{+1.78}
\newcommand{\CaseCDegreePlacementShare}{99.8\%}

\newcommand{\CaseCDegreeWiring}{+1.06}
\newcommand{\CaseCDegreeZStarLower}{+10.62}
\newcommand{\CaseCNDraws}{50}
\newcommand{\CaseCNNulls}{200}

\newcommand{\CaseCSearchMcNSeeds}{1}
\newcommand{\CaseCSearchMcPairs}{100}

\newcommand{\CaseCSearchMcPlacementHeldOutGainSd}{+5.16}

\newcommand{\CaseCSearchMcPlacementHeldOutRel}{+16.6\%}
\newcommand{\CaseCSearchMcPlacementLarger}{84}

\newcommand{\CaseCSearchMcShareRho}{+0.11}

\newcommand{\CaseCSearchMcWiringHeldOutGainSd}{+4.05}

\newcommand{\CaseCSearchMcWiringHeldOutRel}{+13.1\%}

\newcommand{\CaseCSearchNarmaBudget}{1000}

\newcommand{\CaseCSearchNarmaNSeeds}{2}
\newcommand{\CaseCSearchNarmaPairs}{200}

\newcommand{\CaseCSearchNarmaPlacementHeldOutGainSd}{+0.99}

\newcommand{\CaseCSearchNarmaPlacementLarger}{141}

\newcommand{\CaseCSearchNarmaShareHigh}{100.0\%}
\newcommand{\CaseCSearchNarmaShareLow}{98.5\%}
\newcommand{\CaseCSearchNarmaShareRho}{-0.01}

\newcommand{\CaseCSearchNarmaWiringHeldOutGainSd}{+0.55}

\newcommand{\CaseCTopologies}{40}

\newcommand{\CaseCValAnnealedNGraphs}{5}

\newcommand{\CaseCValAnnealedSigGraphs}{4}

\newcommand{\CaseCValDegreeNGraphs}{5}

\newcommand{\CaseCValDegreeSigGraphs}{0}

\newcommand{\CaseCVarianceDraws}{50}
\newcommand{\MechMatchFanIn}{576}
\newcommand{\MechResnetChange}{0.83 to 0.86}

\newcommand{\MechResnetFanInMatchChange}{0.57 to 0.75}
\newcommand{\MechResnetMaxFanIn}{576}
\newcommand{\MechResnetPool}{1.14}
\newcommand{\MechResnetPoolInit}{1.01 to 1.02}

\newcommand{\MechTransplantDropHigh}{3.3}
\newcommand{\MechTransplantDropLow}{2.3}
\newcommand{\MechTransplantGapSign}{0.6}

\newcommand{\MechVggChange}{0.54 to 0.55}
\newcommand{\MechVggCorr}{0.80}
\newcommand{\MechVggFanInMatchChange}{0.63 to 1.02}

\newcommand{\MechVggPool}{1.02 to 1.03}

\newcommand{\MechVggWideChange}{0.23 to 0.50}
\newcommand{\MechVggWideFanIns}{2304 or 4608}
\newcommand{\MechVggWideShare}{74\% to 75\%}

\newcommand{\SignResnetLrrAllRetainedHigh}{103\%}
\newcommand{\SignResnetLrrAllRetainedLow}{97\%}

\newcommand{\SignResnetRewindThousandNinetyFiveRetainedHigh}{28\%}

\newcommand{\SignResnetRewindThousandNinetyRetainedLow}{15\%}

\newcommand{\SignVggLrrAllRetainedHigh}{106\%}
\newcommand{\SignVggLrrAllRetainedLow}{97\%}

\newcommand{\SignVggRewindThousandAllRetainedHigh}{73\%}
\newcommand{\SignVggRewindThousandAllRetainedLow}{62\%}

\newcommand{\znaive}{z_{\mathrm{naive}}}
\newcommand{\zwiring}{z_{\mathrm{wiring}}}
\newcommand{\zstar}{z^{\star}}
\newcommand{\dw}{\Delta_{\omega}}
\newcommand{\sbar}{\bar{s}_{\omega}}
\newcommand{\pplacement}{p_{\mathrm{placement}}}

\newcommand{\rangecell}[1]{\csname CaseARange#1Low\endcsname{} to \csname CaseARange#1High\endcsname}
\newcommand{\sigcell}[1]{\csname CaseARange#1SeedsSig\endcsname/\csname CaseARange#1SeedsRun\endcsname}

\title{Does the Mask Know Where to Cut? \\ Separating Topology from Weight Placement in Rewiring Nulls}

\author{%
  Riccardo Bertamini\textsuperscript{\dag}, Selin Atayeva, Corrado Calamita, Ramiro Pascual, \\
  \textbf{Alisia Picciano, Niccol\`o Pagano} \\[0.4em]
  BAINSA, Universit\`a Bocconi; \textsuperscript{\dag}University of Cambridge \\
  \texttt{name.surname@studbocconi.it}; \textsuperscript{\dag}\texttt{rb2203@cam.ac.uk}
}

\iclrfinalcopy %

\begin{document}
\maketitle
\suppressfloats[t]

\begin{abstract}
Rewiring null models are widely used to test whether the pattern of connections in a weighted network matters. Yet rewiring changes both the connections and the weights assigned to them, so the resulting statistic combines topology with weight placement. We show that this statistic decomposes into wiring and placement terms, provide an exact finite-sample test for placement, and separate placement variance from rewiring variance. The construction applies the null's weight rule to the observed topology as well as to rewired topologies, allowing wiring to be compared under the same treatment of weights. For iterative magnitude pruning of LeNet-300-100 at 95\% sparsity and above, placement is significant for every seed tested; in connectome reservoirs, it accounts for most of the null variance and, for memory capacity, sets the sign of the statistic. A conventional rewiring statistic is therefore not a biased topology statistic but a different quantity that combines wiring and weight placement.

\end{abstract}

\section{Introduction}
\label{sec:intro}

A recurring question about a network is whether its function depends on which nodes are connected, or only on coarser properties such as how many connections each node has. The standard way to answer it is a rewiring null model \citep{rubinov2011weight,vasa2022null}. The connections are rewired at random while chosen properties, such as the degree sequence, are preserved, and the observed network's score is reported as a z-score against the scores of the rewired networks, where a large z-score is interpreted as evidence that the wiring itself matters. The same design is used in connectome reservoir computing, where a brain network serves as the recurrent weights of a reservoir \citep{suarez2021learning}, and in pruning, where the layerwise rearranging ablation of \citet{frankle2021pruning} permutes a sparse mask within each layer, retrains the network, and compares its accuracy with that of the observed mask.

In a weighted network, rewiring a connection also changes its weight. A permuted mask retains a different subset of the initial weights, and a rewired connectome edge is assigned a different weight. The reported statistic therefore mixes wiring with the placement of weights.

\begin{figure}[!h]
  \centering
  \includegraphics[width=\linewidth,trim=0 7 0 7,clip]{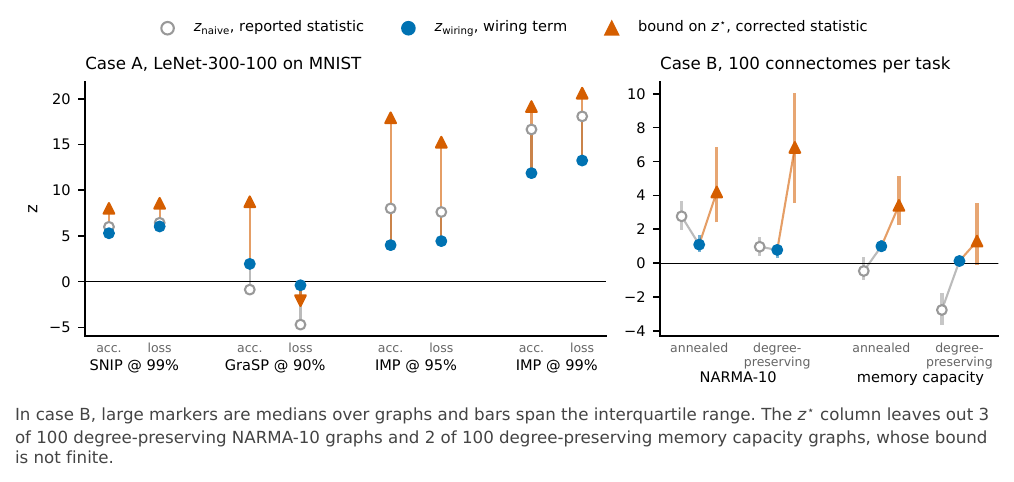}
  \caption{Reported statistic, wiring term, and corrected statistic. Open circles show the reported statistic \(\znaive\), the rewiring-null z-score of the observed structure, and filled circles show the wiring term \(\zwiring\) (Eq.~\ref{eq:decomposition}), which removes placement from the numerator. Triangles show the bound on the corrected statistic \(\zstar\) (Eqs.~\ref{eq:zstar} and~\ref{eq:zstar-bound}), which also removes placement variance from the denominator; they point up for a positive bound and down for a negative one. Case A: pruning masks of LeNet-300-100 (seed 0, exactly paired family; acc., test accuracy; loss, test cross-entropy); case B: connectome reservoirs (Section~\ref{sec:methods}).}
  \label{fig:corrections}
\end{figure}

We separate the two effects by also scoring the observed topology with its weights placed by the null's own weight rule, which assigns weights to the rewired connections. Compared with these matched draws, the reported statistic splits exactly into a wiring term, which compares the observed topology with rewired ones when both carry weights placed by the same rule, and a placement term, which compares the observed placement with placements drawn from that rule. We give an exact test for the placement term. The spread of the null also mixes variation due to rewiring with variation due to placement, so we split the null variance as well and bound the corrected statistic, with placement removed from both (Figure~\ref{fig:corrections}).

\paragraph{Contributions and scope.} The scope is weighted structures, such as pruned networks and connectomes with weighted edges, since without weights there is nothing for the null to place and the placement term is undefined. Our contributions are:
\begin{itemize}
  \item An exact decomposition of the reported statistic into wiring and placement terms, with a standard error for the wiring term and a pilot-based choice of the number \(K\) of matched draws (Proposition~\ref{prop:decomposition}, Corollary~\ref{cor:samplecomplexity}).
  \item An exact finite-sample test for the placement term (Proposition~\ref{prop:placement}).
  \item A decomposition of the null variance into placement and rewiring components, with a bound on the corrected statistic (Proposition~\ref{prop:decomposition} and Equation~\ref{eq:zstar-bound}).
  \item Case studies that re-examine the rearranging ablation and separate topology from placement in connectome reservoirs, and a domain-agnostic package implementing all of the above.
\end{itemize}

Existing fixed-topology surrogates, which randomize only the weights, are applied separately from the rewiring null. Our work is novel in pairing the two: we apply the null's own weight rule to the observed topology, which separates the reported statistic into the part due to wiring and the part due to the placement of weights, and shows how much each contributes. The identity behind this split is elementary, and the importance of weight signs is known \citep{zhou2019deconstructing,gadhikar2024masks}.

\section{Related work}
\label{sec:related}

Degree-preserving rewiring originates in the edge swaps of \citet{maslov2002specificity}, and \citet{vasa2022null} classify network nulls by what each preserves and randomizes. When the swaps are applied to a weighted network, each weight usually moves with its edge \citep{milisav2025annealing};
\citet{rubinov2011weight} instead reassign the weights to approximate the observed node strengths (each node's sum of edge weights), and \citet{milisav2025annealing} place them by simulated annealing to match those strengths. A fixed-topology surrogate keeps the observed topology and randomizes only the weights.
\citet{ansmann2011constrained,ansmann2012surrogate} apply such surrogates to complete graphs, which
have no topology to rewire, and standardize network measures against them. \citet{alstott2014unifying} show that whether a rich club is
found in the topology or in the weights depends on which of the two the null randomizes, and
\citet{liu2018quantifying} compare a rewiring null and a weight shuffle on the
fixed topology to separate the effects of topology and weights on link prediction.

In pruning, a winning ticket loses its advantage when its mask is kept and its initial weights are redrawn \citep{frankle2019lottery}, and the layerwise rearranging ablation moves the mask over fixed weights \citep{frankle2021pruning}. Masks from pruning at initialization keep or even improve their accuracy under this ablation or with their weights redrawn \citep{frankle2021pruning,su2020sanity}, so the contrast with iterative magnitude pruning (IMP) is known. \citet{su2020sanity} run both kinds of control as separate checks of three trials each: rearranging leaves tickets rewound to initialization unaffected, whereas shuffling the weights on the fixed mask harms tickets obtained with learning-rate rewinding, which keeps the trained weights and restarts the learning-rate schedule \citep{renda2020comparing}. Matched draws permute the same weight values rather than drawing new ones, so they isolate placement; the decomposition tests it for each method and sparsity and measures how much of the mask's advantage over its rearrangements is due to wiring (Section~\ref{sec:results-pruning}). Rearranging also reduces the accuracy of tickets reset to an early iteration at high sparsity \citep{morcos2019one}. The signs of the initial weights can suffice for a ticket \citep{zhou2019deconstructing}, whereas permuting rewound weights within layers and sign classes shows that magnitudes carry the state of early training in deeper networks \citep{frankle2020early}. Recent work attributes the benefit of learning-rate rewinding to early
sign changes \citep{gadhikar2024masks} or to a favorable sign configuration \citep{oh2025sign}. 

Studies of connectome reservoirs compare the observed wiring with degree-preserving nulls \citep{suarez2021learning,suarez2024conn2res}. In the reference implementation of \citet{suarez2021learning} the weights move with the swapped edges, so the null changes both the wiring and the placement of weights. \citet{costi2025drosophila} find that shuffling the connectome's weights on its own topology affects performance as much as randomizing the topology, two effects that the decomposition separates within one rewiring null (Section~\ref{sec:results-connectomes}), and \citet{morra2023connectome}
find that a reservoir with the connectome's weights permuted or redrawn can perform worse than the observed one. \citet{damicelli2022brain} draw new weights in every condition, including the observed topology, so their comparison concerns wiring alone and uses the observed weights at most through their rank order.

These studies use a rewiring null, a fixed-topology surrogate, or both, as separate comparisons; we report the weight rules and draw counts of each control (Appendix Table~\ref{tab:survey}).
\section{Methods}
\label{sec:methods}

\subsection{Setup and notation}
\label{sec:setup}

\begin{figure}[h]
  \centering
  \includegraphics[width=\textwidth]{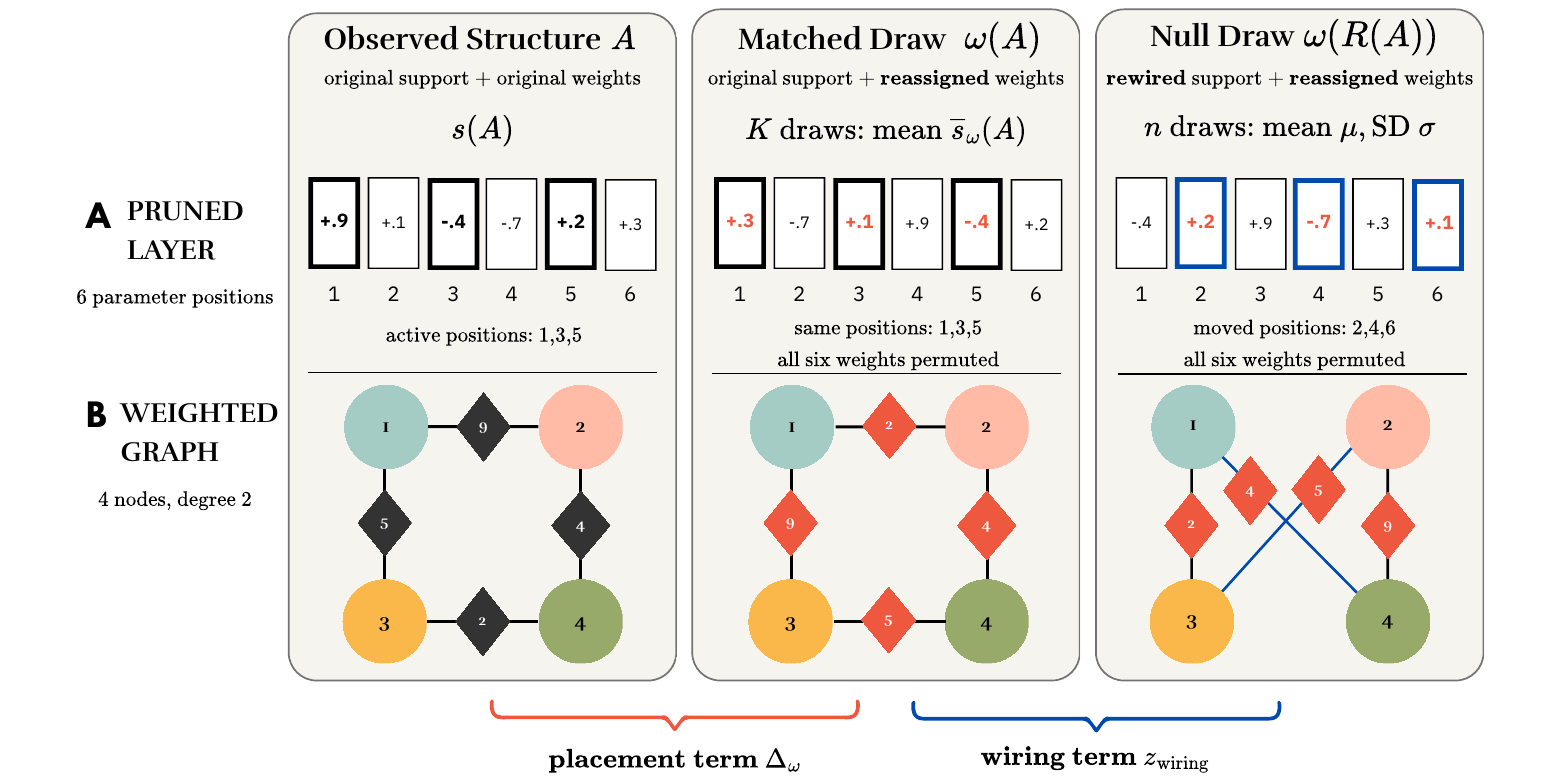}
\caption{How a matched draw is built, for one layer of a pruned network (top, case A; the mask keeps the outlined positions) and for a weighted graph (bottom, case B). A null draw (right) rewires the topology with \(R\) (blue) and places the weights with \(\omega\) (red); a matched draw (middle) applies \(\omega\) alone to the observed topology (Equations~\ref{eq:matched-side} and~\ref{eq:decomposition}).}
  \label{fig:draws}
\end{figure}

Let \(A\) be an observed weighted structure, such as a pruned network or a weighted connectome, and \(s(A)\) a score oriented so that larger values are better. A null family \(\mathcal{N}=(R,\omega)\) pairs two rules (Figure~\ref{fig:draws}). The rewiring rule \(R\) changes the binary topology, the set of connections that exist, while keeping chosen properties: for pruning masks (case A) it shuffles the mask within each layer, keeping each layer's number of connections, and for connectomes (case B) it swaps the endpoints of two edges at a time, keeping every node's degree \citep{maslov2002specificity}. The weight rule \(\omega\) places a fixed multiset of weights without changing the values. In case A it permutes all of each layer's weights, so the mask keeps a random subset of them; in case B the degree-preserving family assigns the weights to the edges uniformly at random, and the annealed family places them by simulated annealing so that each node's strength stays close to the observed ones \citep{milisav2025annealing}. A null draw \(\omega(R(A))\) applies both rules, and the \(n\) null draws form the null ensemble, whose mean and standard deviation, which estimate \(\mu\) and \(\sigma\) in Equation~\ref{eq:null-moments}, standardize the reported statistic. A matched draw \(\omega(A)\) applies \(\omega\) alone, to the observed topology: the network keeps its mask and the connectome its edges, and only the weights move. Both kinds of draw use \(\omega\), so the wiring term below compares topologies under that weight rule, and another \(\omega\) can give another wiring term (Section~\ref{sec:results-connectomes}).
All expectations below are
conditional on \(A\). We write
\par\noindent
\begin{eqcolumn}{0.65}
\begin{equation}
  \mu = \mathbb{E}_{R,\omega}\!\left[s\!\left(\omega(R(A))\right)\right], \quad
  \sigma^2 = \operatorname{Var}_{R,\omega}\!\left[s\!\left(\omega(R(A))\right)\right],
  \label{eq:null-moments}
\end{equation}
\end{eqcolumn}%
\hfill
\begin{eqcolumn}{0.34}
\begin{equation}
  \sbar(A) = \mathbb{E}_{\omega}\!\left[s\!\left(\omega(A)\right)\right].
  \label{eq:matched-side}
\end{equation}
\end{eqcolumn}

\par\noindent The matched mean in Equation~\ref{eq:matched-side} is estimated from \(K\) matched draws.

\subsection{Decomposition and inference}
\label{sec:statements}

The reported statistic is a ratio, and placement enters both its numerator and its denominator.

\begin{proposition}[Decomposition of the reported statistic]
\label{prop:decomposition}
For any null family with \(\sigma>0\), the reported statistic splits as
\begin{align}
  \znaive
  &= \frac{s(A)-\mu}{\sigma}
    = \frac{\sbar(A)-\mu}{\sigma}
   + \frac{s(A)-\sbar(A)}{\sigma}
   = \zwiring+\dw .
  \label{eq:decomposition}
\end{align}
Conditioning on the rewired topology, the null variance in its denominator splits as (\ref{eq:variance-split}), and the corrected statistic \(\zstar\), with placement removed from both the numerator and the denominator, is (\ref{eq:zstar}).
\par\noindent
\begin{eqcolumn}{0.62}
\begin{equation}
  \sigma^2
  = \underbrace{\mathbb{E}_{R}\!\left[
       \operatorname{Var}_{\omega}(s\mid R)\right]}_{\sigma^2_{\mathrm{placement}}}
   + \underbrace{\operatorname{Var}_{R}\!\left[
       \mathbb{E}_{\omega}(s\mid R)\right]}_{\sigma^2_{\mathrm{rewiring}}}
  \label{eq:variance-split}
\end{equation}
\end{eqcolumn}%
\hfill
\begin{eqcolumn}{0.36}
\begin{equation}
  \zstar = \frac{\sbar(A)-\mu}{\sigma_{\mathrm{rewiring}}}
  \label{eq:zstar}
\end{equation}
\end{eqcolumn}

\end{proposition}
\begin{proof}
For Equation~\ref{eq:decomposition}, add and subtract \(\sbar(A)\) in the numerator and divide both terms by \(\sigma\). Equation~\ref{eq:variance-split} is the law of total variance {\citep[Section~4.4]{casella2002statistical}.}%
\end{proof}

We call \(\zwiring\) the wiring term and \(\dw\) the placement term. Proposition~\ref{prop:decomposition} conditions on the chosen topology, so it does not require the topology to be independent of the weights. For a mask pruned by weight magnitude, this dependence appears in \(\dw\).

\begin{proposition}[Exact placement test]
\label{prop:placement}
Let \(S_0=s(A)\) and \(S_k=s(\omega_k(A))\) for independent matched draws
\(k=1,\ldots,K\). Let \(m=(K+1)^{-1}\sum_{i=0}^{K}S_i\), define
\(d_i=|S_i-m|\), and set
\begin{align}
  \pplacement
  &= \frac{1+\#\{k\geq 1:d_k\geq d_0\}}{K+1}.
  \label{eq:placement-rank}
\end{align}
Under the null hypothesis that the observed placement is itself a draw from \(\omega\), the scores and hence the deviations are exchangeable. Therefore
\(\Pr(\pplacement\leq\alpha)\leq\alpha\) $\forall$ \(\alpha\). The test is exact and two-sided,
and its smallest attainable value is \(1/(K+1)\) \citep{phipson2010permutation}.
\end{proposition}
\begin{proof}
This is a Monte Carlo test \citep{barnard1963discussion,hope1968simplified}.
Because centering by the pooled mean is permutation-equivariant, exchangeability of the scores
implies exchangeability of the \(d_i\). Every rank of \(d_0\) is then equally likely, and the \(1+\#\{\cdot\}\) construction keeps the bound under ties.
\end{proof}

The test rejects, and the placement term is significant, when \(\pplacement<0.05\). %
The test requires no distributional assumption. It is needed because \(\dw\) compares a single fixed score with an estimated mean. Larger \(K\) makes only the matched mean more precise, so a large placement term can arise from the variability of one
structure alone.

The rewiring variance in Equation~\ref{eq:variance-split} cannot be read off the null ensemble, because every null draw changes the topology and the placement together. We estimate it from nested draws, \(T\) topologies rewired by \(R\) with \(J\) placements drawn by \(\omega\) on each. The spread of the placements on one topology measures the placement variance. The spread of the topology means measures the rewiring variance plus a known fraction of the placement variance, which we subtract. The estimate can be zero by chance, so the bound on \(\zstar\) divides by an upper confidence limit on the rewiring variance instead.

For topology \(t\), let \(\bar S_t\) and \(v_t\) be the mean and sample variance of its \(J\)
placement scores. Let \(V_{\bar S}\) be the sample variance of the \(T\) topology means and set
\(\widehat{\sigma}^2_{\mathrm{placement}}=T^{-1}\sum_t v_t\). Then
\par\noindent
\begin{eqcolumn}{0.49}
\begin{equation}
  \mathbb{E}[V_{\bar S}]
  = \sigma^2_{\mathrm{rewiring}}
   + \frac{\sigma^2_{\mathrm{placement}}}{J},
  \label{eq:variance-bias}
\end{equation}
\end{eqcolumn}%
\hfill
\begin{eqcolumn}{0.49}
\begin{equation}
  \widehat{\sigma}^2_{\mathrm{rewiring}}
  = \left[V_{\bar S}
   - \frac{\widehat{\sigma}^2_{\mathrm{placement}}}{J}\right]_{+},
  \label{eq:variance-estimator}
\end{equation}
\end{eqcolumn}
\par\noindent where \([x]_{+}=\max(x,0)\); this is the analysis-of-variance estimator of a one-way random-effects model, with the topologies as groups and the placements as replicates \citep{searle1992variance}. With the \(T\) topology means treated as normal (Appendix~\ref{app:estimators}), \((T-1)V_{\bar S}\) divided by its expectation is close to
\(\chi^{2}_{T-1}\). The resulting chi-square one-sided 95\% upper confidence limit on
\(\sigma^2_{\mathrm{rewiring}}\) is \(U_R^2\) in Equation~\ref{eq:variance-upper}, where \(\chi^{2}_{0.05,\,T-1}\) is the 5th percentile of \(\chi^{2}_{T-1}\) and the pooled within-topology variance, which has \(T(J-1)\) degrees of freedom, is treated as known. Whenever \(U_R\) is at least \(\sigma_{\mathrm{rewiring}}\), the bound in Equation~\ref{eq:zstar-bound} holds. %

\par\noindent
\begin{eqcolumn}{0.64}
\begin{equation}
  U_R^2
  = \left[\frac{(T-1)\,V_{\bar S}}{\chi^{2}_{0.05,\,T-1}} %
   - \frac{\widehat{\sigma}^2_{\mathrm{placement}}}{J}\right]_{+}
  \label{eq:variance-upper}
\end{equation}
\end{eqcolumn}%
\hfill
\begin{eqcolumn}{0.34}
\begin{equation}
  |\zstar| \geq \left|\frac{\sbar(A)-\mu}{U_R}\right|
  \label{eq:zstar-bound}
\end{equation}
\end{eqcolumn}
\par\noindent
We report the bound as \(\zwiring\,\widehat{\sigma}_{\mathrm{split}}/U_R\), with \(\widehat{\sigma}^2_{\mathrm{split}}\) the sum of the two variance estimates, so it has the sign of \(\zwiring\) and \(\zstar\). Table~\ref{tab:denominator} gives \(\widehat{\sigma}_{\mathrm{split}}/U_R\), a lower bound on \(\sigma/\sigma_{\mathrm{rewiring}}\).

\begin{corollary}[Matched-draw complexity]
\label{cor:samplecomplexity}
The contribution of the matched draws to the standard error of the estimated wiring term, and the
number of matched draws needed to reduce it to \(\epsilon\), are
\begin{align}
  \operatorname{SE}[\widehat{\zwiring}]
  &= \frac{\operatorname{SD}_{\omega}[s(\omega(A))]}{\sigma\sqrt{K}}, &
  K &\geq
  \left(\frac{\operatorname{SD}_{\omega}[s(\omega(A))]}{\sigma\epsilon}\right)^2 .
  \label{eq:sample-complexity}
\end{align}
\end{corollary}
The variance ratio in Equation~\ref{eq:sample-complexity} can be measured in a pilot run, so \(K\) can be fixed before the full run. The standard errors of \(\zwiring\) in Section~\ref{sec:results} also include terms from the null draws, which grow with \(\zwiring^{2}\) (Appendix~\ref{app:estimators}).

\subsection{Sign--magnitude split}
\label{sec:recursive}

When the placement test rejects, the same construction can divide the placement term along a
property that \(\omega\) randomizes. The weight rule \(\omega_{\mathrm{sign}}\) permutes weights
within sign classes, preserving the signed multiset and the sign at every position. With
\(\bar s_{\mathrm{sign}}(A)=\mathbb{E}_{\omega_{\mathrm{sign}}}
[s(\omega_{\mathrm{sign}}(A))]\),
\begin{align}
  \dw
    &= \frac{s(A)-\bar s_{\mathrm{sign}}(A)}{\sigma}
   + \frac{\bar s_{\mathrm{sign}}(A)-\sbar(A)}{\sigma}
   = \Delta_{\mathrm{magnitude}} + \Delta_{\mathrm{sign}},
  \label{eq:recursive-split}
\end{align}
where the magnitude component measures the effect of the magnitudes given the observed signs, and the sign component the effect of the signs once the magnitudes are permuted. The split costs \(K\) further scores and no second null ensemble. The magnitude component is tested by Proposition~\ref{prop:placement} with \(\omega_{\mathrm{sign}}\) in place of \(\omega\). The split is ordered. The reverse order would assign the interaction of sign and magnitude differently, but permuting signs over fixed magnitudes is not an exact weight rule, because it can change the signed multiset.

\subsection{Experimental setup}
\label{sec:protocol}

\paragraph{Case A: pruning masks.}
\label{sec:casea}
We train LeNet-300-100 on MNIST for \CaseAEpochs{} epochs with the \texttt{open\_lth} settings
\citep{frankle2020openlth}. The grid covers random pruning, magnitude pruning, SNIP, GraSP,
SynFlow, and IMP
\citep{lee2019snip,wang2020grasp,tanaka2020synflow,frankle2019lottery} at 50\%, 70\%, 80\%, 90\%, 95\%, 98\%, and 99\% sparsity; one method at one sparsity is a cell. Magnitude pruning, SNIP, GraSP, and SynFlow are the initialization-time methods, and random pruning is the control. IMP rewinds to initialization. The literal family reproduces the rearranging ablation. Its null draws, unlike those of Section~\ref{sec:setup}, apply \(R\) alone and shuffle each layer's mask over the fixed initial weights. The exactly paired family also permutes the weights on the null side, so both sides apply one weight rule.
Each cell uses \CaseANNulls{} null draws per family and \CaseANDraws{} matched draws, which the two families share. The denominator decomposition uses \CaseAVarTopologies{} rewired topologies with \CaseAVarDraws{} placements each, on \CaseAVarCells{} cells chosen after the main grid had been run (IMP @ 95\% and 99\%, GraSP @ 90\%, and SNIP @ 99\%), which illustrate the decomposition and are not a sample of the grid. As the two readouts, we record test accuracy, which \citet{frankle2021pruning} report for the rearranging ablation, and test cross-entropy (loss in the tables), which uses the full predictive distribution and resolves differences about an order of magnitude smaller, both from the same runs over \CaseASeeds{} seeds, which set the initial weights. For each seed, the biases and the order of the training data are fixed, so the score is a deterministic function of the mask and its weights. Appendix~\ref{app:protocol} describes the CIFAR-10 runs with ResNet-20 and VGG-16, in which the weights that the kept connections carry before retraining come from a rewinding point, the initialization, iteration \CaseACifarRewindSteps{}, or the end of training under learning-rate rewinding. These runs use the exactly paired family with \CaseACifarNNulls{} null and \CaseACifarNDraws{} matched draws, which under learning-rate rewinding act only within the previous pruning round's support.

\paragraph{Case B: connectome reservoirs.}
\label{sec:casec}
We use \CaseCValDegreeNGraphs{} adult connectomes at an 83-region parcellation and the NARMA-10 task \citep{atiya2000new} on an echo-state reservoir built from the connectome \citep{suarez2021learning}. The score is the negative normalized root-mean-square error. The two null families are the degree-preserving and annealed families of Section~\ref{sec:setup}. On these graphs the annealed rule recovers the observed node strengths almost exactly, so its matched draws mainly change how each node's strength is divided among its edges (Section~\ref{sec:limitations}). Each graph uses \CaseCNNulls{} null and \CaseCNDraws{} matched draws, and the denominator decomposition uses \CaseCTopologies{} rewired topologies with \CaseCVarianceDraws{} placements each. The reservoir seeds and input draws are fixed, so the score is a deterministic function of the weighted graph and the spread of the null ensemble reflects structural variation only.

We repeated the analysis on a cohort of \CaseCCohortNarmaDegreeNGraphs{} adult connectomes, including the \CaseCValDegreeNGraphs{} above, from the braingraph.org release \citep{kerepesi2017braingraph}. Besides NARMA-10 we used a second task, the linear memory capacity \citep{jaeger2002short}, which sums over delays the squared correlation, above a chance level, between the input and its reconstruction from the reservoir state. To compare weight placement and wiring as targets for design, from each connectome of the cohort we also ran two searches, each proposing \CaseCSearchNarmaBudget{} swaps and keeping a swap only when it improved the score. The placement search swaps the weights of two edges, and the wiring search swaps two edges together with their weights while keeping every node's degree. We used \CaseCSearchNarmaNSeeds{} search seeds for NARMA-10 and \CaseCSearchMcNSeeds{} for memory capacity, and scored the best structure of each search again on reservoir seeds and input draws that the search did not use.

\section{Results}
\label{sec:results}

\subsection{Pruning masks}
\label{sec:results-pruning}
On LeNet-300-100 under the exactly paired family, the reported statistic for IMP @ 95\%, 98\%, and 99\% sparsity ranged from \CaseAAllSeedsImpHighExaNaiveLow{} to \CaseAAllSeedsImpHighExaNaiveHigh{}
across both readouts and all \CaseASeeds{} seeds
(Table~\ref{tab:casea}). The placement term ranged from \CaseAAllSeedsImpHighExaDeltaLow{} to \CaseAAllSeedsImpHighExaDeltaHigh{}, and the placement test rejected in all \CaseAAllSeedsImpHighCases{} cases, one for each combination of sparsity, readout, and seed. The two null families give nearly the same placement term (Appendix Table~\ref{tab:app-families}).
 The sign--magnitude split attributes this placement term to the signs of the initial weights (Table~\ref{tab:casea} and Appendix Figure~\ref{fig:sign}). The magnitude component never exceeded \CaseAAllSeedsImpHighExaMagAbsMax{} in absolute value and was significant in \CaseAAllSeedsImpHighExaMagSig{} of the \CaseAAllSeedsImpHighCases{} cases, whereas the sign component ranged from \CaseAAllSeedsImpHighExaSignLow{} to \CaseAAllSeedsImpHighExaSignHigh{}, under both readouts.
\begin{table}[t]
\centering
\caption{Case A on LeNet-300-100/MNIST under the exactly paired family. Each entry gives the
range over \CaseASeeds{} seeds, and ``sig.'' counts the cases with $\pplacement < 0.05$. %
}
\label{tab:casea}
\tablesize
\setlength{\tabcolsep}{3pt}
\begin{tabular}{llrrrcrr}
\toprule
cell & readout & $\znaive$ & $\zwiring$ & $\dw$ & sig. & $\Delta_{\mathrm{magnitude}}$ & $\Delta_{\mathrm{sign}}$ \\
\midrule
IMP @ 95\% & acc.
  & \rangecell{ImpNinetyFiveExaAccNaive} & \rangecell{ImpNinetyFiveExaAccWiring}
  & \rangecell{ImpNinetyFiveExaAccDelta} & \sigcell{ImpNinetyFiveExaAcc}
  & \rangecell{ImpNinetyFiveExaAccMag} & \rangecell{ImpNinetyFiveExaAccSign} \\
           & loss
  & \rangecell{ImpNinetyFiveExaLossNaive} & \rangecell{ImpNinetyFiveExaLossWiring}
  & \rangecell{ImpNinetyFiveExaLossDelta} & \sigcell{ImpNinetyFiveExaLoss}
    & \rangecell{ImpNinetyFiveExaLossMag} & \rangecell{ImpNinetyFiveExaLossSign} \\

IMP @ 98\% & acc.
  & \rangecell{ImpNinetyEightExaAccNaive} & \rangecell{ImpNinetyEightExaAccWiring}
  & \rangecell{ImpNinetyEightExaAccDelta} & \sigcell{ImpNinetyEightExaAcc}
  & \rangecell{ImpNinetyEightExaAccMag} & \rangecell{ImpNinetyEightExaAccSign} \\
           & loss
  & \rangecell{ImpNinetyEightExaLossNaive} & \rangecell{ImpNinetyEightExaLossWiring}
  & \rangecell{ImpNinetyEightExaLossDelta} & \sigcell{ImpNinetyEightExaLoss}
    & \rangecell{ImpNinetyEightExaLossMag} & \rangecell{ImpNinetyEightExaLossSign} \\

IMP @ 99\% & acc.
  & \rangecell{ImpNinetyNineExaAccNaive} & \rangecell{ImpNinetyNineExaAccWiring}
  & \rangecell{ImpNinetyNineExaAccDelta} & \sigcell{ImpNinetyNineExaAcc}
  & \rangecell{ImpNinetyNineExaAccMag} & \rangecell{ImpNinetyNineExaAccSign} \\
           & loss
  & \rangecell{ImpNinetyNineExaLossNaive} & \rangecell{ImpNinetyNineExaLossWiring}
  & \rangecell{ImpNinetyNineExaLossDelta} & \sigcell{ImpNinetyNineExaLoss}
  & \rangecell{ImpNinetyNineExaLossMag} & \rangecell{ImpNinetyNineExaLossSign} \\
\midrule
IMP @ 90\% & acc.
  & \rangecell{ImpNinetyExaAccNaive} & \rangecell{ImpNinetyExaAccWiring}
  & \rangecell{ImpNinetyExaAccDelta} & \sigcell{ImpNinetyExaAcc}
  & \rangecell{ImpNinetyExaAccMag} & \rangecell{ImpNinetyExaAccSign} \\
           & loss
  & \rangecell{ImpNinetyExaLossNaive} & \rangecell{ImpNinetyExaLossWiring}
  & \rangecell{ImpNinetyExaLossDelta} & \sigcell{ImpNinetyExaLoss}
  & \rangecell{ImpNinetyExaLossMag} & \rangecell{ImpNinetyExaLossSign} \\

GraSP @ 90\% & acc.
  & \rangecell{GraspNinetyExaAccNaive} & \rangecell{GraspNinetyExaAccWiring}
  & \rangecell{GraspNinetyExaAccDelta} & \sigcell{GraspNinetyExaAcc}
  & \rangecell{GraspNinetyExaAccMag} & \rangecell{GraspNinetyExaAccSign} \\
             & loss
  & \rangecell{GraspNinetyExaLossNaive} & \rangecell{GraspNinetyExaLossWiring}
  & \rangecell{GraspNinetyExaLossDelta} & \sigcell{GraspNinetyExaLoss}
  & \rangecell{GraspNinetyExaLossMag} & \rangecell{GraspNinetyExaLossSign} \\
\bottomrule
\end{tabular}
\end{table}

For IMP on ResNet-20 at 95\% sparsity (Table~\ref{tab:cifar-rewind}), the reported statistic is larger at iteration \CaseACifarRewindSteps{} and under learning-rate rewinding than at initialization, and the wiring term is consistent with zero only under learning-rate rewinding. At the rewinding point at iteration \CaseACifarRewindSteps{} (seed 0, accuracy), the standard error of the wiring term is \CaseACifarImpNinetyFiveExaAccSeFull{}, of which the matched-draw component alone is \CaseACifarImpNinetyFiveExaAccMcSe{}.

\begin{table}[t]
\centering
\caption{IMP on ResNet-20/CIFAR-10 at 95\% sparsity with three rewinding points. Exactly paired family, \(n=\CaseACifarNNulls{}\), \(K=\CaseACifarNDraws{}\). Ranges span both readouts and \CaseACifarSeeds{} seeds; ``sig.'' counts the cases in which the placement test rejects.}
\label{tab:cifar-rewind}
\tablesize
\setlength{\tabcolsep}{10pt}
\begin{tabular}{@{}lrrrc@{}}
\toprule
rewinding point & $\znaive$ & $\zwiring$ & $\dw$ & sig. \\
\midrule
initialization
  & \CaseACifarRewindZeroAllSeedsNaiveLow{}--\CaseACifarRewindZeroAllSeedsNaiveHigh{}
  & \CaseACifarRewindZeroAllSeedsWiringLow{}--\CaseACifarRewindZeroAllSeedsWiringHigh{}
  & \CaseACifarRewindZeroAllSeedsDeltaLow{}--\CaseACifarRewindZeroAllSeedsDeltaHigh{}
  & \CaseACifarRewindZeroAllSeedsSig{}/\CaseACifarRewindZeroAllSeedsRows{} \\
iteration \CaseACifarRewindSteps{}
  & \CaseACifarAllSeedsNaiveLow{}--\CaseACifarAllSeedsNaiveHigh{}
  & \CaseACifarAllSeedsWiringLow{}--\CaseACifarAllSeedsWiringHigh{}
  & \CaseACifarAllSeedsDeltaLow{}--\CaseACifarAllSeedsDeltaHigh{}
  & \CaseACifarAllSeedsSig{}/\CaseACifarAllSeedsRows{} \\
learning-rate rewinding
  & \CaseACifarLrrAllSeedsNaiveLow{}--\CaseACifarLrrAllSeedsNaiveHigh{}
  & \CaseACifarLrrAllSeedsWiringLow{}--\CaseACifarLrrAllSeedsWiringHigh{}
  & \CaseACifarLrrAllSeedsDeltaLow{}--\CaseACifarLrrAllSeedsDeltaHigh{}
  & \CaseACifarLrrAllSeedsSig{}/\CaseACifarLrrAllSeedsRows{} \\
\bottomrule
\end{tabular}
\end{table}

Under learning-rate rewinding, the wiring terms, from \CaseACifarLrrAllSeedsWiringLow{} to \CaseACifarLrrAllSeedsWiringHigh{}, were each within two standard errors of zero (largest standard error \CaseACifarLrrAllSeedsSeFullMax{}), so placement accounts for almost the entire statistic (\CaseACifarLrrAllSeedsShareLow{} to \CaseACifarLrrAllSeedsShareHigh{}). The magnitude component was significant in only \CaseACifarLrrAllSeedsMagSig{} of \CaseACifarLrrAllSeedsSplitRows{} cases. On the accuracy readout, the sign component accounted for \SignResnetLrrAllRetainedLow{} to \SignResnetLrrAllRetainedHigh{} of the placement term.

On VGG-16 with CIFAR-10, IMP @ 95\% sparsity under learning-rate rewinding was run at \CaseAVggLrrSeeds{} seeds. The wiring terms, from \CaseAVggLrrAllSeedsWiringLow{} to \CaseAVggLrrAllSeedsWiringHigh{}, were each within two standard errors of zero (largest standard error \CaseAVggLrrAllSeedsSeFullMax{}), and placement accounted for \CaseAVggLrrAllSeedsShareLow{} to \CaseAVggLrrAllSeedsShareHigh{} of the statistic. The placement test rejected in \CaseAVggLrrAllSeedsSig{} of \CaseAVggLrrAllSeedsRows{} cases, the magnitude component was significant in \CaseAVggLrrAllSeedsMagSig{} of \CaseAVggLrrAllSeedsSplitRows{}, and on the accuracy readout the sign component accounted for \SignVggLrrAllRetainedLow{} to \SignVggLrrAllRetainedHigh{} of the placement term. Rewound to iteration \CaseAVggRewindSteps{} instead (\CaseAVggSeeds{} seeds), VGG-16 gave wiring terms from \CaseAVggAllSeedsWiringLow{} to \CaseAVggAllSeedsWiringHigh{} and placement accounted for \CaseAVggAllSeedsShareLow{} to \CaseAVggAllSeedsShareHigh{} of the statistic. The placement test rejected in \CaseAVggAllSeedsSig{} of \CaseAVggAllSeedsRows{} cases, the magnitude component was significant in \CaseAVggAllSeedsMagSig{} of \CaseAVggAllSeedsSplitRows{} but smaller than the sign component in every case, and on the accuracy readout the sign component accounted for \SignVggRewindThousandAllRetainedLow{} to \SignVggRewindThousandAllRetainedHigh{} of the placement term.

At the rewinding point at iteration \CaseACifarRewindSteps{}, IMP on ResNet-20 was also run at 90\% and 98\% sparsity, at \CaseACifarNinetySeeds{} seeds each. The wiring term grew with sparsity. It ranged from \CaseACifarNinetyAllSeedsWiringLow{} to \CaseACifarNinetyAllSeedsWiringHigh{} at 90\%, from \CaseACifarAllSeedsWiringLow{} to \CaseACifarAllSeedsWiringHigh{} at 95\%, and from \CaseACifarNinetyEightAllSeedsWiringLow{} to \CaseACifarNinetyEightAllSeedsWiringHigh{} at 98\%, while placement accounted for less of the statistic (\CaseACifarNinetyAllSeedsShareLow{} to \CaseACifarNinetyAllSeedsShareHigh{} at 90\%, \CaseACifarAllSeedsShareLow{} to \CaseACifarAllSeedsShareHigh{} at 95\%, \CaseACifarNinetyEightAllSeedsShareLow{} to \CaseACifarNinetyEightAllSeedsShareHigh{} at 98\%). The placement test rejected in every case at all three sparsities. At 90\% and 95\% the magnitude component was significant in every case, and on the accuracy readout the sign component accounted for \SignResnetRewindThousandNinetyRetainedLow{} to \SignResnetRewindThousandNinetyFiveRetainedHigh{} of the placement term. At 98\% the magnitude component was significant in \CaseACifarNinetyEightAllSeedsMagSig{} of \CaseACifarNinetyEightAllSeedsSplitRows{} cases and larger than the sign component in \CaseACifarNinetyEightAllSeedsMagLedRows{}, so signs and magnitudes share the placement term.    

\begin{figure}[t]
  \centering
  \includegraphics[width=\linewidth]{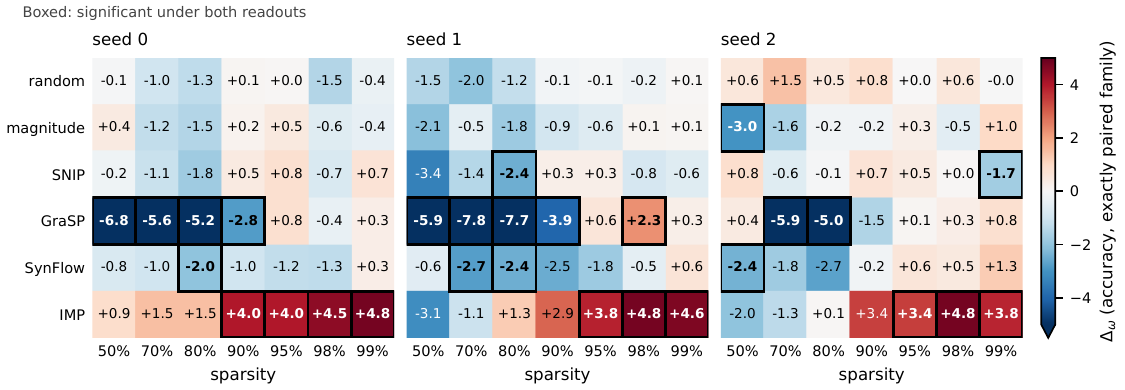}
  \caption{Placement term \(\dw\) for every method, sparsity, and seed.  A box marks a cell in which the placement test rejects under both readouts (the test is the same under both null families); only IMP @ 95\% sparsity and above, and GraSP @ 70\% and 80\%, are} boxed at every seed.
  \label{fig:grid}
\end{figure}

At 90\% sparsity and above, the initialization-time methods did not produce a reproducible placement term (significant under both readouts at every seed; Figure~\ref{fig:grid}). Of the \CaseAAllSeedsPaiCells{} cells of magnitude pruning, SNIP, GraSP, and SynFlow, only \CaseAAllSeedsPaiCellsAnySeedAllSig{} were significant under both readouts at any seed, and none at more than \CaseAAllSeedsPaiMaxSeedsAllSig{} of the \CaseASeeds{} seeds. For GraSP @ 90\%, the test rejected under both readouts at \CaseAAllSeedsGraspNinetySeedsAllSig{} of \CaseAAllSeedsGraspNinetySeedsRun{} seeds. IMP @ 90\% was significant under both readouts at only \CaseAAllSeedsImpNinetySeedsAllSig{} of \CaseAAllSeedsImpNinetySeedsRun{} seeds.

At 50\%, 70\%, and 80\% sparsity, run at \CaseAModSeeds{} seeds, no seed gave a placement term for IMP that the test rejected under both readouts. The wiring term of IMP grew with sparsity. Under the exactly paired family and the accuracy readout it ranged from \CaseAModRangeImpFiftyExaAccWiringLow{} to \CaseAModRangeImpFiftyExaAccWiringHigh{} at 50\%, from \CaseAModRangeImpEightyExaAccWiringLow{} to \CaseAModRangeImpEightyExaAccWiringHigh{} at 80\%, from \CaseARangeImpNinetyFiveExaAccWiringLow{} to \CaseARangeImpNinetyFiveExaAccWiringHigh{} at 95\%, and from \CaseARangeImpNinetyNineExaAccWiringLow{} to \CaseARangeImpNinetyNineExaAccWiringHigh{} at 99\%. GraSP had a reproducible negative placement term at 70\% and 80\%. At both sparsities the test rejected with \(\dw<0\) under both readouts at every seed, and in every one of these cases all \CaseAModNDraws{} matched draws scored better than GraSP's own placement. On the accuracy readout, the mean matched score exceeded GraSP's accuracy by \CaseAModGraspPermGainLow{} to \CaseAModGraspPermGainHigh{} points. No other method was significant under both readouts at every seed.

At 90\% sparsity and above, neither a large placement term nor an atypical weight multiset made the test reject. In the random-pruning control, which has no placement structure by construction, \(|\dw|\) reached \CaseAAllSeedsControlMaxDelta{}, yet no cell was significant under both readouts at any seed. Magnitude pruning retained the most atypical weight multiset at these sparsities (at 90\% sparsity, the mean magnitude of its kept weights had a closed-form z-score of \CaseADiagMagnitudeNinetyPlacementZ{} against the matched draws), yet the placement test never rejected for any of its cells at these sparsities.

\subsection{Connectome reservoirs}
\label{sec:results-connectomes}

For NARMA-10 under the degree-preserving family, the placement test rejected for \CaseCValDegreeSigGraphs{} of the \CaseCValDegreeNGraphs{} connectomes and for \CaseCCohortNarmaDegreeSigGraphs{} of the \CaseCCohortNarmaDegreeNGraphs{} in the cohort (Table~\ref{tab:casec}). Under the annealed family it rejected for \CaseCValAnnealedSigGraphs{} of \CaseCValAnnealedNGraphs{} and for \CaseCCohortNarmaAnnealedSigGraphs{} of \CaseCCohortNarmaAnnealedNGraphs{}. For memory capacity, the test rejected for \CaseCCohortMcDegreeSigGraphs{} graphs under the degree-preserving family and for \CaseCCohortMcAnnealedSigGraphs{} under the annealed family. Under the degree-preserving family the reported statistic was negative for every graph (\CaseCCohortMcDegreeNaiveLow{} to \CaseCCohortMcDegreeNaiveHigh{}, mean \CaseCCohortMcDegreeNaive{}), whereas the wiring term ranged from \CaseCCohortMcDegreeWiringLow{} to \CaseCCohortMcDegreeWiringHigh{} with mean \CaseCCohortMcDegreeWiring{}, and the placement term averaged \CaseCCohortMcDegreeDelta{}. Under the annealed family the reported statistic averaged \CaseCCohortMcAnnealedNaive{} and the wiring term \CaseCCohortMcAnnealedWiring{}.

Scored on held-out reservoir seeds, the placement search improved NARMA-10 by \CaseCSearchNarmaPlacementHeldOutGainSd{} null standard deviations of the degree-preserving family on average and the wiring search by \CaseCSearchNarmaWiringHeldOutGainSd{}, and the placement search gained more in \CaseCSearchNarmaPlacementLarger{} of \CaseCSearchNarmaPairs{} paired searches. For memory capacity the gains were \CaseCSearchMcPlacementHeldOutGainSd{} and \CaseCSearchMcWiringHeldOutGainSd{} standard deviations (\CaseCSearchMcPlacementHeldOutRel{} and \CaseCSearchMcWiringHeldOutRel{} of the observed capacity), with the placement search ahead in \CaseCSearchMcPlacementLarger{} of \CaseCSearchMcPairs{}. Across graphs, the rank correlation between the placement share of the null variance (\CaseCSearchNarmaShareLow{} to \CaseCSearchNarmaShareHigh{} for NARMA-10) and the placement search's advantage was \CaseCSearchNarmaShareRho{} for NARMA-10 and \CaseCSearchMcShareRho{} for memory capacity.

\begin{table}[t]
\centering
\caption{Case B: means of the decomposition over \CaseCCohortNarmaDegreeNGraphs{} adult connectomes for each task and null family, with $n=\CaseCNNulls$ null draws and $K=\CaseCNDraws$ matched draws. The last column counts the graphs for which the placement test rejects.}
\label{tab:casec}
\small
\begin{tabular}{llrrrr}
\toprule
task & null family & $\znaive$ & $\zwiring$ & $\dw$ & graphs with $\pplacement < 0.05$ \\ %
\midrule
NARMA-10 & degree-preserving & \CaseCCohortNarmaDegreeNaive & \CaseCCohortNarmaDegreeWiring & \CaseCCohortNarmaDegreeDelta & \CaseCCohortNarmaDegreeSigGraphs{} of \CaseCCohortNarmaDegreeNGraphs \\
 & annealed & \CaseCCohortNarmaAnnealedNaive & \CaseCCohortNarmaAnnealedWiring & \CaseCCohortNarmaAnnealedDelta & \CaseCCohortNarmaAnnealedSigGraphs{} of \CaseCCohortNarmaAnnealedNGraphs \\

memory capacity & degree-preserving & \CaseCCohortMcDegreeNaive & \CaseCCohortMcDegreeWiring & \CaseCCohortMcDegreeDelta & \CaseCCohortMcDegreeSigGraphs{} of \CaseCCohortMcDegreeNGraphs \\
 & annealed & \CaseCCohortMcAnnealedNaive & \CaseCCohortMcAnnealedWiring & \CaseCCohortMcAnnealedDelta & \CaseCCohortMcAnnealedSigGraphs{} of \CaseCCohortMcAnnealedNGraphs \\
\bottomrule
\end{tabular}
\end{table}

\subsection{Denominator decomposition}
\label{sec:results-denominator}
\begin{figure}[h]
  \centering
  \includegraphics[width=\linewidth,trim=0 6 0 5,clip]{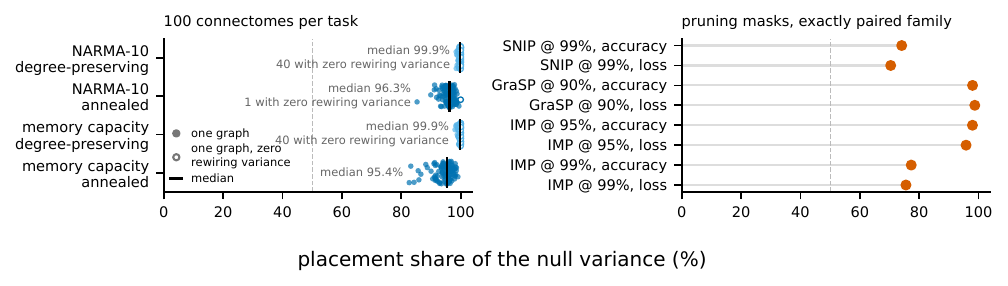}
  \caption{Share of the null variance due to placement, for each of the \CaseCCohortNarmaDegreeNGraphs{} connectomes under each task and null family and for each pruning cell in which the variance was decomposed. Open circles mark connectomes whose estimated rewiring variance is zero; labels give medians.}

  \label{fig:variance}
\end{figure}

On the cohort, placement accounted on average for \CaseCCohortNarmaDegreePlacementShare{} of the null variance under the degree-preserving family and \CaseCCohortNarmaAnnealedPlacementShare{} under the annealed family for NARMA-10, and for \CaseCCohortMcDegreePlacementShare{} and \CaseCCohortMcAnnealedPlacementShare{} for memory capacity (Figure~\ref{fig:variance}); on the \CaseCValDegreeNGraphs{} connectomes of Table~\ref{tab:denominator}, it accounted for \CaseCDegreePlacementShare{} and \CaseCAnnealedPlacementShare{} with NARMA-10. Under the degree-preserving family the estimated rewiring variance was zero for \CaseCDegreeFloored{} of the \CaseCValDegreeNGraphs{} connectomes, and in the cohort for \CaseCCohortNarmaDegreeFloored{} of \CaseCCohortNarmaDegreeNGraphs{} graphs with NARMA-10 and \CaseCCohortMcDegreeFloored{} with memory capacity. On the \CaseCValDegreeNGraphs{} connectomes, propagating the standard error of the numerator does not move any bound on \(\zstar\) across zero. For memory capacity under the degree-preserving family, the bound on \(\zstar\) averaged \CaseCCohortMcDegreeZStarLower{} over the graphs where it was defined (all but \CaseCCohortMcDegreeBoundUndefined{}), against a mean reported statistic of \CaseCCohortMcDegreeNaive{}.

In the four pruning cells, placement accounted for \CaseAVarSnipNinetyNineExaLossPlacementShare{} to \CaseAVarGraspNinetyExaLossPlacementShare{} of the null variance (Table~\ref{tab:denominator}), less under IMP @ 99\% than under IMP @ 95\%. For IMP @ 95\% under accuracy, correcting the numerator moves the statistic toward zero and correcting the denominator moves it away from zero. For GraSP @ 90\%, the correction reverses the sign under accuracy but not under cross-entropy.
\begin{table}[h]
\centering
\caption{Denominator decomposition: the share of the null variance due to placement, a lower bound on
$\sigma/\sigma_{\mathrm{rewiring}}$, and the resulting bound on $\zstar$. Case A uses seed 0, with
$T$ rewired topologies and $J$ placements each (Appendix~\ref{app:protocol}); case B gives means over the \CaseCValDegreeNGraphs{} connectomes.}
\label{tab:denominator}
\scriptsize
\setlength{\tabcolsep}{3pt}
\begin{tabular}{llrrrrr}
\toprule
cell & readout or task & $\znaive$ & $\zwiring$ & placement share of $\sigma^{2}$ & $\sigma/\sigma_{\mathrm{rewiring}} \ge$ & $\zstar$ bound \\
\midrule
IMP @ 95\%   & acc.  & \CaseAImpNinetyFiveExaAccNaive & \CaseAImpNinetyFiveExaAccWiring
  & \CaseAVarImpNinetyFiveExaAccPlacementShare & \CaseAVarImpNinetyFiveExaAccInflationLower
  & \CaseAVarImpNinetyFiveExaAccZStarLower \\
             & loss  & \CaseAImpNinetyFiveExaLossNaive & \CaseAImpNinetyFiveExaLossWiring
  & \CaseAVarImpNinetyFiveExaLossPlacementShare & \CaseAVarImpNinetyFiveExaLossInflationLower
  & \CaseAVarImpNinetyFiveExaLossZStarLower \\
IMP @ 99\%   & acc.  & \CaseAImpNinetyNineExaAccNaive & \CaseAImpNinetyNineExaAccWiring
  & \CaseAVarImpNinetyNineExaAccPlacementShare & \CaseAVarImpNinetyNineExaAccInflationLower
  & \CaseAVarImpNinetyNineExaAccZStarLower \\
             & loss  & \CaseAImpNinetyNineExaLossNaive & \CaseAImpNinetyNineExaLossWiring
  & \CaseAVarImpNinetyNineExaLossPlacementShare & \CaseAVarImpNinetyNineExaLossInflationLower
  & \CaseAVarImpNinetyNineExaLossZStarLower \\
SNIP @ 99\%  & acc.  & \CaseASnipNinetyNineExaAccNaive & \CaseASnipNinetyNineExaAccWiring
  & \CaseAVarSnipNinetyNineExaAccPlacementShare & \CaseAVarSnipNinetyNineExaAccInflationLower
  & \CaseAVarSnipNinetyNineExaAccZStarLower \\
             & loss  & \CaseASnipNinetyNineExaLossNaive & \CaseASnipNinetyNineExaLossWiring
  & \CaseAVarSnipNinetyNineExaLossPlacementShare & \CaseAVarSnipNinetyNineExaLossInflationLower
  & \CaseAVarSnipNinetyNineExaLossZStarLower \\
GraSP @ 90\% & acc.  & \CaseAGraspNinetyExaAccNaive & \CaseAGraspNinetyExaAccWiring
  & \CaseAVarGraspNinetyExaAccPlacementShare & \CaseAVarGraspNinetyExaAccInflationLower
  & \CaseAVarGraspNinetyExaAccZStarLower \\
             & loss  & \CaseAGraspNinetyExaLossNaive & \CaseAGraspNinetyExaLossWiring
  & \CaseAVarGraspNinetyExaLossPlacementShare & \CaseAVarGraspNinetyExaLossInflationLower
  & \CaseAVarGraspNinetyExaLossZStarLower \\
\midrule
connectomes, annealed          & NARMA-10 & \CaseCAnnealedNaive & \CaseCAnnealedWiring
  & \CaseCAnnealedPlacementShare & \CaseCAnnealedInflationLower & \CaseCAnnealedZStarLower \\
connectomes, degree-preserving & NARMA-10 & \CaseCDegreeNaive & \CaseCDegreeWiring
  & \CaseCDegreePlacementShare & \CaseCDegreeInflationLower & \CaseCDegreeZStarLower \\
\bottomrule
\end{tabular}
\end{table}

\section{Discussion}
\label{sec:discussion}
For IMP on LeNet-300-100, the advantage of the mask over its rearrangements is partly an advantage in which initial weights it keeps. For the initialization-time methods, which showed no reproducible placement term at 90\% sparsity and above, the reported statistic reflects wiring at these sparsities, except for GraSP @ 90\%, where placement can reverse the sign of the reported statistic under accuracy (Section~\ref{sec:results-denominator}). At 70\% and 80\%, the matched draws give GraSP's masks a better weight assignment than GraSP's own. A comparison of a pruning method's masks with their rearrangements therefore mixes wiring and placement, and adding matched draws shows whether the method chooses good connections or good weights to keep. On ResNet-20, the wiring term depends on the rewinding point. On both LeNet-300-100 and ResNet-20, the wiring term of IMP grows with sparsity, and on ResNet-20 placement accounts for less of the statistic, so wiring accounts for more of it as sparsity increases, consistent with the finding that the connectivity of a mask matters at extreme sparsity \citep{vysogorets2023connectivity,pham2023towards}.
The learning-rate rewinding result, which holds on both ResNet-20 and VGG-16, confirms earlier work.
 The fixed-mask shuffle of \citet{su2020sanity} showed that trained weights matter for tickets from learning-rate rewinding, and \citet{gadhikar2024masks} and \citet{oh2025sign} attribute its benefit to the signs; the decomposition adds a standard error for the wiring term and an exact test for the placement term. At iteration \CaseACifarRewindSteps{} and 95\% sparsity, the magnitudes carry most of the placement term on ResNet-20, consistent with
\citet{frankle2020early}, and the signs carry most of it on VGG-16.

Placement accounts for most of the null variance wherever variance was decomposed. On the connectomes, a search over weight placement improved the reservoirs more than a search over wiring with the same budget, on reservoir seeds the searches did not use. Because the rewiring variance is only part of the null variance, removing placement from the denominator can only increase the magnitude of the wiring term, whereas removing the placement term from the numerator moves the statistic toward zero when the two terms have the same sign, and can increase its magnitude when they have opposite signs, as it does on average for memory capacity under the annealed family. The two corrections can therefore move the statistic in opposite directions, as they do for IMP @ 95\%.
\section{Limitations}
\label{sec:limitations}
The main pruning grid uses a single architecture and dataset, LeNet-300-100 on MNIST, a setting of
the ablation under study that its authors describe as ``not representative of larger-scale
settings'' \citep[Appendix K]{frankle2021pruning}. The decomposition holds for the statistic in
general, but the absence of a reproducible placement term for initialization-time methods holds on this network at 90\% sparsity and above. On CIFAR-10, ResNet-20 was replicated over seeds at 90\%, 95\%, and 98\% sparsity (Appendix Table~\ref{tab:app-cifar-cells}) and VGG-16 at 95\%, so the CIFAR-10 study covers two architectures and is not a sparsity grid. The placement test cannot return a p-value below \(1/(K+1)\); with \(K=\CaseACifarNDraws{}\) on CIFAR-10, a p-value at this minimum shows that the observed score lies outside every matched score, not by how much. The connectome study covers \CaseCCohortNarmaDegreeNGraphs{} adult graphs from one release at one parcellation, with two reservoir tasks, so it does not establish how the placement term varies across parcellations or other reservoir scores. The placement share of the degree-preserving family's null variance varied little across these graphs, so the design searches cannot show whether this share predicts which search gains more.

The sign--magnitude split is ordered, and the reverse order would assign the interaction of sign and magnitude differently. This matters little for IMP on MNIST at 95\% sparsity and above, where the magnitude component is small beside the sign component, but more for the CIFAR cells rewound to iteration \CaseACifarRewindSteps{}, where both are large. The variance estimator can return zero even with \(J=\CaseCVarianceDraws{}\) (Section~\ref{sec:results-denominator}), which leaves only the bound on \(\zstar\). At the connectome scale studied here the annealed weight rule reproduces the strength sequence closely, but not every node's strength, and less closely on smaller graphs. Finally, the placement term is defined only for weighted structures.

\section{Conclusion}
\label{sec:conclusion}
We introduce a decomposition of rewiring-null statistics on weighted structures, to separate the effect of wiring from the effect of weight placement, which a rewiring null changes together. We obtain it by applying the null's own weight rule to the observed topology, which splits the reported statistic exactly into a wiring term and a placement term, admits an exact test for the placement term, and splits the null variance into placement and rewiring components. For IMP masks on LeNet-300-100 at 95\% sparsity and above, the placement term is significant at every seed and is carried by the signs of the initial weights, and on ResNet-20 and VGG-16 with learning-rate rewinding it accounts for almost the entire statistic. In connectome reservoirs, placement accounts for most of the null variance, and removing it from the denominator increases the magnitude of the statistic. For memory capacity under the degree-preserving family, the sign of the reported statistic comes from the placement term.

Topology claims based on a weighted rewiring null should state the rewiring and weight rules and report the number \(K\) of matched draws with the number of null draws. They should give \(\zwiring\) with its standard error and \(\dw\) with \(\pplacement\). They should also decompose the denominator and, when the estimated rewiring variance is zero, report the bound on \(\zstar\). When the placement test rejects, a split along a property that the weight rule randomizes, such as sign and magnitude, shows what the placement term consists of.

Other image datasets and connectome parcellations, larger architectures, one-shot pruning of large language models, and weighted graph-learning applications remain to be examined.

\subsection*{AI use statement}

Generative AI tools were used to aid and polish the writing of this paper. In particular, they were used to polish the wording of the Related Works section, Methods section, Results section and of the Appendices, and to help with \LaTeX{} formatting and the alignment of equations and tables. We reviewed every resulting change and take responsibility for the final text.

\subsection*{Reproducibility statement}

The code is available at \url{https://github.com/Riccardo8888/Does-the-Mask-Know-Where-to-Cut-Separating-Topology-from-Weight-Placement-in-Rewiring-Nulls}. It includes the reservoir scorer of case B, the cache of trained scores, the pruning masks, and every results file used in this paper. Every training run and every reservoir score in Section~\ref{sec:protocol} is a deterministic function of the structure it scores and of fixed seeds. The \CaseCCohortNarmaDegreeNGraphs{} adult connectomes of case B are retrieved from the braingraph.org release under the Human Connectome Project terms of use. A script in the repository checks each file against a stored hash.
Section~\ref{sec:methods} states every assumption.

\subsection*{Acknowledgments}
Data were provided in part by the Human Connectome Project, WU-Minn Consortium (Principal Investigators: David Van Essen and Kamil Ugurbil; 1U54MH091657) funded by the 16 NIH Institutes and Centers that support the NIH Blueprint for Neuroscience Research; and by the McDonnell Center for Systems Neuroscience at Washington University.

\bibliography{references}
\bibliographystyle{iclr2027_conference}

\appendix
\renewenvironment{revpar}{\begin{snugshade}}{\end{snugshade}}
\section{Full results for case A}
\label{app:casea}

\begin{figure}[h]
  \centering
  \includegraphics[width=\linewidth,trim=0 6 0 5,clip]{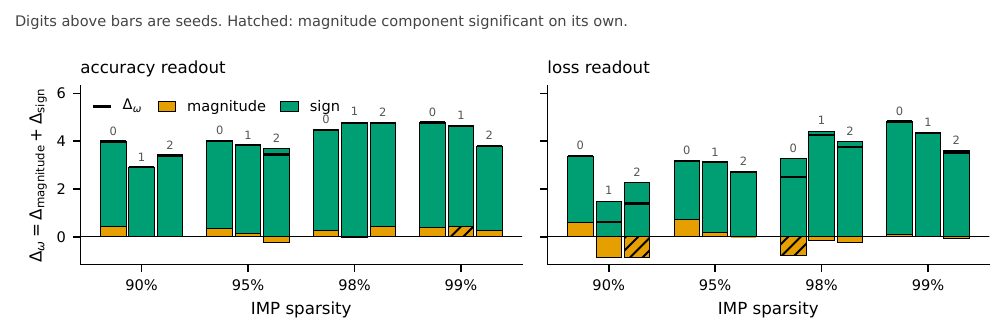}
  \caption{Sign magnitude split of the IMP placement term for both readouts and all seeds. Hatching marks a significant magnitude component.}
  \label{fig:sign}
\end{figure}

Tables~\ref{tab:app-grid-accuracy} and~\ref{tab:app-grid-loss} give every cell from 90\% to 99\% sparsity at every seed under the exactly paired family: the reported statistic, the wiring term, the placement term, and the placement test. Table~\ref{tab:app-families} gives, for each of these cells, the largest difference between that family and the literal reproduction of the ablation over both readouts and every seed. The literal family's own rows are in the released results files. All three tables are generated from those files by the same script that produces every number in the main text. Tables~\ref{tab:app-moderate-accuracy} and~\ref{tab:app-moderate-loss} give the cells at 50\%, 70\%, and 80\% sparsity in the same form. Figure~\ref{fig:sign} shows the sign--magnitude split of every IMP cell at 90\% sparsity and above.

\begin{table}[p]
\centering
\caption{Case A at 90 to 99\% sparsity, every cell, exactly paired family, accuracy readout, one block per seed. Columns within a block: $\znaive$, $\zwiring$, $\dw$, $\pplacement$. Generated from the results files.}
\label{tab:app-grid-accuracy}
\scriptsize
\setlength{\tabcolsep}{3pt}
\begin{tabular}{lrrrrrrrrrrrr}
\toprule
cell & \multicolumn{4}{c}{seed 0} & \multicolumn{4}{c}{seed 1} & \multicolumn{4}{c}{seed 2} \\
\cmidrule(lr){2-5} \cmidrule(lr){6-9} \cmidrule(lr){10-13}
 & $\znaive$ & $\zwiring$ & $\dw$ & $p$ & $\znaive$ & $\zwiring$ & $\dw$ & $p$ & $\znaive$ & $\zwiring$ & $\dw$ & $p$ \\
\midrule
random @ 90\% & -0.06 & -0.17 & +0.11 & 0.980 & -0.11 & +0.02 & -0.13 & 0.941 & +0.79 & -0.04 & +0.83 & 0.510 \\
random @ 95\% & +0.15 & +0.11 & +0.05 & 0.706 & +0.06 & +0.14 & -0.08 & 0.510 & +0.08 & +0.08 & +0.00 & 1.000 \\
random @ 98\% & -1.13 & +0.32 & -1.45 & 0.078 & -0.15 & +0.09 & -0.23 & 0.804 & +0.60 & +0.04 & +0.56 & 0.431 \\
random @ 99\% & +0.64 & +0.99 & -0.35 & 0.686 & +1.33 & +1.27 & +0.06 & 0.941 & +0.71 & +0.73 & -0.02 & 0.980 \\
\addlinespace
magnitude @ 90\% & +0.31 & +0.14 & +0.17 & 0.863 & -0.88 & +0.05 & -0.93 & 0.392 & -0.33 & -0.17 & -0.16 & 0.843 \\
magnitude @ 95\% & +0.61 & +0.11 & +0.50 & 0.549 & -0.54 & +0.10 & -0.64 & 0.490 & +0.23 & -0.05 & +0.28 & 0.804 \\
magnitude @ 98\% & -0.05 & +0.55 & -0.60 & 0.510 & +0.28 & +0.14 & +0.14 & 0.804 & -0.83 & -0.29 & -0.54 & 0.647 \\
magnitude @ 99\% & -0.00 & +0.43 & -0.43 & 0.608 & -0.34 & -0.44 & +0.10 & 0.902 & +0.89 & -0.10 & +0.99 & 0.235 \\
\addlinespace
SNIP @ 90\% & +2.47 & +2.00 & +0.46 & 0.667 & +1.78 & +1.48 & +0.29 & 0.784 & +2.45 & +1.77 & +0.68 & 0.510 \\
SNIP @ 95\% & +2.70 & +1.91 & +0.79 & 0.608 & +1.37 & +1.08 & +0.30 & 0.784 & +1.90 & +1.43 & +0.46 & 0.667 \\
SNIP @ 98\% & +4.34 & +5.08 & -0.74 & 0.569 & +2.64 & +3.47 & -0.83 & 0.373 & +3.16 & +3.12 & +0.04 & 0.961 \\
SNIP @ 99\% & +5.99 & +5.29 & +0.70 & 0.196 & +5.37 & +5.99 & -0.62 & 0.353 & +2.53 & +4.26 & -1.74 & 0.039 \\
\addlinespace
GraSP @ 90\% & -0.88 & +1.93 & -2.81 & 1/51 & -2.76 & +1.19 & -3.95 & 1/51 & +0.49 & +1.98 & -1.50 & 0.216 \\
GraSP @ 95\% & +2.74 & +1.95 & +0.79 & 0.549 & +1.98 & +1.38 & +0.59 & 0.627 & +1.81 & +1.72 & +0.09 & 0.922 \\
GraSP @ 98\% & +3.35 & +3.73 & -0.38 & 0.667 & +4.71 & +2.42 & +2.29 & 1/51 & +4.35 & +4.02 & +0.33 & 0.627 \\
GraSP @ 99\% & +4.73 & +4.41 & +0.32 & 0.392 & +3.57 & +3.27 & +0.30 & 0.549 & +5.90 & +5.10 & +0.79 & 0.078 \\
\addlinespace
SynFlow @ 90\% & -0.99 & +0.01 & -1.00 & 0.451 & -2.15 & +0.33 & -2.48 & 0.039 & -0.09 & +0.07 & -0.16 & 0.922 \\
SynFlow @ 95\% & -0.90 & +0.33 & -1.23 & 0.235 & -1.29 & +0.53 & -1.82 & 0.078 & +1.16 & +0.54 & +0.62 & 0.510 \\
SynFlow @ 98\% & +2.97 & +4.25 & -1.28 & 0.196 & +3.29 & +3.79 & -0.51 & 0.549 & +3.62 & +3.14 & +0.49 & 0.667 \\
SynFlow @ 99\% & +7.07 & +6.73 & +0.34 & 0.647 & +5.67 & +5.04 & +0.63 & 0.431 & +8.50 & +7.23 & +1.26 & 0.176 \\
\addlinespace
IMP @ 90\% & +6.59 & +2.60 & +3.99 & 1/51 & +5.35 & +2.44 & +2.91 & 1/51 & +5.65 & +2.25 & +3.40 & 1/51 \\
IMP @ 95\% & +8.00 & +3.99 & +4.02 & 1/51 & +7.99 & +4.16 & +3.83 & 1/51 & +7.27 & +3.83 & +3.44 & 1/51 \\
IMP @ 98\% & +12.33 & +7.86 & +4.48 & 1/51 & +13.31 & +8.54 & +4.77 & 1/51 & +12.22 & +7.45 & +4.77 & 1/51 \\
IMP @ 99\% & +16.64 & +11.86 & +4.78 & 1/51 & +15.95 & +11.30 & +4.65 & 1/51 & +14.29 & +10.49 & +3.80 & 1/51 \\
\bottomrule
\end{tabular}
\end{table}

\begin{table}[p]
\centering
\caption{Case A at 90 to 99\% sparsity, every cell, exactly paired family, test cross-entropy readout, one block per seed. Columns within a block: $\znaive$, $\zwiring$, $\dw$, $\pplacement$. Generated from the results files.}
\label{tab:app-grid-loss}
\scriptsize
\setlength{\tabcolsep}{3pt}
\begin{tabular}{lrrrrrrrrrrrr}
\toprule
cell & \multicolumn{4}{c}{seed 0} & \multicolumn{4}{c}{seed 1} & \multicolumn{4}{c}{seed 2} \\
\cmidrule(lr){2-5} \cmidrule(lr){6-9} \cmidrule(lr){10-13}
 & $\znaive$ & $\zwiring$ & $\dw$ & $p$ & $\znaive$ & $\zwiring$ & $\dw$ & $p$ & $\znaive$ & $\zwiring$ & $\dw$ & $p$ \\
\midrule
random @ 90\% & +1.56 & +0.12 & +1.43 & 0.216 & -0.08 & +0.12 & -0.20 & 0.843 & +1.83 & -0.02 & +1.85 & 0.059 \\
random @ 95\% & +0.40 & +0.08 & +0.32 & 0.333 & -0.25 & +0.08 & -0.33 & 0.314 & -0.04 & -0.04 & -0.00 & 1.000 \\
random @ 98\% & -1.40 & +0.41 & -1.81 & 1/51 & -0.06 & +0.13 & -0.20 & 0.784 & +0.48 & +0.05 & +0.43 & 0.549 \\
random @ 99\% & +0.79 & +1.44 & -0.64 & 0.588 & +2.19 & +1.82 & +0.37 & 0.627 & +1.07 & +1.05 & +0.02 & 1.000 \\
\addlinespace
magnitude @ 90\% & -1.25 & +0.28 & -1.53 & 0.078 & -2.15 & +0.06 & -2.20 & 0.059 & -1.21 & -0.22 & -0.99 & 0.373 \\
magnitude @ 95\% & +0.85 & +0.15 & +0.69 & 0.373 & +1.04 & +0.32 & +0.72 & 0.431 & +0.24 & +0.16 & +0.08 & 0.902 \\
magnitude @ 98\% & -0.04 & +0.45 & -0.49 & 0.549 & +0.61 & +0.26 & +0.35 & 0.529 & -0.69 & -0.14 & -0.55 & 0.608 \\
magnitude @ 99\% & +1.01 & +0.48 & +0.53 & 0.471 & -0.22 & -0.41 & +0.19 & 0.882 & +1.41 & -0.32 & +1.73 & 0.059 \\
\addlinespace
SNIP @ 90\% & -0.88 & -1.38 & +0.49 & 0.765 & -1.15 & -1.65 & +0.50 & 0.804 & -1.49 & -2.04 & +0.55 & 0.608 \\
SNIP @ 95\% & +0.22 & -1.47 & +1.69 & 0.255 & -1.49 & -1.35 & -0.14 & 0.980 & -1.72 & -1.27 & -0.44 & 0.804 \\
SNIP @ 98\% & +5.20 & +5.23 & -0.03 & 0.961 & +2.67 & +4.02 & -1.34 & 0.098 & +4.48 & +3.34 & +1.13 & 0.216 \\
SNIP @ 99\% & +6.43 & +6.03 & +0.40 & 0.529 & +5.86 & +6.20 & -0.34 & 0.627 & +3.33 & +5.00 & -1.67 & 0.039 \\
\addlinespace
GraSP @ 90\% & -4.70 & -0.40 & -4.30 & 1/51 & -4.24 & -0.90 & -3.35 & 1/51 & -0.70 & -0.37 & -0.33 & 0.745 \\
GraSP @ 95\% & +0.49 & -0.70 & +1.19 & 0.373 & -0.38 & -0.54 & +0.16 & 0.784 & +0.37 & -0.39 & +0.76 & 0.510 \\
GraSP @ 98\% & +4.54 & +4.11 & +0.43 & 0.667 & +4.75 & +2.75 & +2.00 & 1/51 & +5.64 & +4.70 & +0.95 & 0.373 \\
GraSP @ 99\% & +5.50 & +4.96 & +0.54 & 0.118 & +4.14 & +3.79 & +0.36 & 0.412 & +6.44 & +5.53 & +0.90 & 0.039 \\
\addlinespace
SynFlow @ 90\% & -3.14 & -2.59 & -0.55 & 0.667 & -2.98 & -2.50 & -0.47 & 0.706 & -2.62 & -2.60 & -0.02 & 0.980 \\
SynFlow @ 95\% & -1.86 & -2.12 & +0.25 & 0.843 & -5.35 & -2.19 & -3.16 & 0.039 & -1.34 & -2.00 & +0.65 & 0.529 \\
SynFlow @ 98\% & +2.72 & +4.57 & -1.85 & 1/51 & +3.12 & +3.38 & -0.26 & 0.784 & +3.81 & +3.33 & +0.48 & 0.667 \\
SynFlow @ 99\% & +6.93 & +7.44 & -0.50 & 0.529 & +5.86 & +6.08 & -0.22 & 0.784 & +9.44 & +8.23 & +1.20 & 0.137 \\
\addlinespace
IMP @ 90\% & +6.15 & +2.77 & +3.38 & 1/51 & +3.05 & +2.43 & +0.63 & 0.471 & +3.70 & +2.30 & +1.40 & 0.098 \\
IMP @ 95\% & +7.61 & +4.43 & +3.18 & 1/51 & +7.68 & +4.56 & +3.12 & 1/51 & +6.89 & +4.17 & +2.72 & 1/51 \\
IMP @ 98\% & +11.10 & +8.59 & +2.51 & 1/51 & +14.42 & +10.14 & +4.27 & 1/51 & +12.81 & +9.05 & +3.76 & 1/51 \\
IMP @ 99\% & +18.07 & +13.24 & +4.83 & 1/51 & +16.91 & +12.56 & +4.34 & 1/51 & +15.61 & +12.08 & +3.53 & 1/51 \\
\bottomrule
\end{tabular}
\end{table}

\begin{table}[p]
\centering
\caption{The two pruning families agree. For every cell at 90 to 99\% sparsity, the largest absolute difference between the exactly paired family and the literal family, over both readouts and every seed, in $\znaive$ and in $\dw$. Generated from the results files.}
\label{tab:app-families}
\small
\begin{tabular}{lrr}
\toprule
cell & $\max |\delta \znaive|$ & $\max |\delta \dw|$ \\
\midrule
random @ 90\% & 0.27 & 0.09 \\
random @ 95\% & 0.11 & 0.04 \\
random @ 98\% & 0.15 & 0.19 \\
random @ 99\% & 0.57 & 0.07 \\
\addlinespace
magnitude @ 90\% & 0.33 & 0.14 \\
magnitude @ 95\% & 0.28 & 0.08 \\
magnitude @ 98\% & 0.34 & 0.12 \\
magnitude @ 99\% & 0.37 & 0.41 \\
\addlinespace
SNIP @ 90\% & 0.36 & 0.07 \\
SNIP @ 95\% & 0.34 & 0.13 \\
SNIP @ 98\% & 0.98 & 0.15 \\
SNIP @ 99\% & 1.26 & 0.16 \\
\addlinespace
GraSP @ 90\% & 0.67 & 0.51 \\
GraSP @ 95\% & 0.42 & 0.10 \\
GraSP @ 98\% & 0.73 & 0.11 \\
GraSP @ 99\% & 1.35 & 0.17 \\
\addlinespace
SynFlow @ 90\% & 0.29 & 0.14 \\
SynFlow @ 95\% & 0.27 & 0.04 \\
SynFlow @ 98\% & 0.62 & 0.30 \\
SynFlow @ 99\% & 1.14 & 0.15 \\
\addlinespace
IMP @ 90\% & 0.78 & 0.54 \\
IMP @ 95\% & 0.91 & 0.50 \\
IMP @ 98\% & 1.76 & 0.48 \\
IMP @ 99\% & 1.40 & 0.45 \\
\bottomrule
\end{tabular}
\end{table}

\begin{table}[p]
\centering
\caption{Every ResNet-20/CIFAR-10 cell: method, target sparsity, rewinding point (the iteration rewound to, or LR for learning-rate rewinding), seed, and under each readout the reported statistic, the wiring term with its standard error, the placement term, its share of the reported statistic, the exact placement test, and the ordered split. Exactly paired family throughout. Generated from the results files. The results file of each cell records the accelerator it was scored on.}
\label{tab:app-cifar-cells}
\scriptsize
\setlength{\tabcolsep}{4pt}
\begin{tabular}{lrrr l rrrrrrr}
\toprule
method & sparsity & rewinding point & seed & readout & $\znaive$ & $\zwiring$ (SE) & $\dw$ & share & $\pplacement$ & $\Delta_{\mathrm{mag}}$ & $\Delta_{\mathrm{sign}}$ \\
\midrule
IMP & 90\% & 1000 & 0 & accuracy & +13.05 & +1.18 (0.23) & +11.87 & +91\% & 1/41 & +9.71 & +2.16 \\
 & & &  & loss & +6.79 & +1.06 (0.23) & +5.73 & +84\% & 1/41 & +3.50 & +2.22 \\
IMP & 90\% & 1000 & 1 & accuracy & +15.56 & +1.24 (0.28) & +14.32 & +92\% & 1/41 & +12.24 & +2.08 \\
 & & &  & loss & +10.04 & +1.27 (0.25) & +8.77 & +87\% & 1/41 & +6.79 & +1.97 \\
IMP & 90\% & 1000 & 2 & accuracy & +12.85 & +1.14 (0.26) & +11.71 & +91\% & 1/41 & +9.61 & +2.11 \\
 & & &  & loss & +5.77 & +0.96 (0.24) & +4.81 & +83\% & 1/41 & +2.99 & +1.82 \\
\addlinespace
IMP & 95\% & 0 & 0 & accuracy & +1.56 & +1.65 (0.28) & -0.10 & -6\% & 0.951 & +0.03 & -0.13 \\
 & & &  & loss & +1.77 & +1.63 (0.27) & +0.13 & +7\% & 0.951 & +0.10 & +0.03 \\
IMP & 95\% & 0 & 1 & accuracy & +1.53 & +1.04 (0.25) & +0.49 & +32\% & 0.732 & +0.12 & +0.37 \\
 & & &  & loss & +1.74 & +1.12 (0.27) & +0.63 & +36\% & 0.561 & +0.20 & +0.43 \\
IMP & 95\% & 0 & 2 & accuracy & +3.25 & +1.52 (0.34) & +1.73 & +53\% & 0.195 & +1.40 & +0.32 \\
 & & &  & loss & +2.15 & +1.81 (0.30) & +0.34 & +16\% & 0.659 & +0.29 & +0.06 \\
\addlinespace
IMP & 95\% & 1000 & 0 & accuracy & +13.31 & +2.57 (0.36) & +10.75 & +81\% & 1/41 & +7.69 & +3.06 \\
 & & &  & loss & +13.86 & +2.43 (0.34) & +11.43 & +82\% & 1/41 & +8.32 & +3.10 \\
IMP & 95\% & 1000 & 1 & accuracy & +14.21 & +2.42 (0.32) & +11.79 & +83\% & 1/41 & +9.31 & +2.49 \\
 & & &  & loss & +13.36 & +2.35 (0.30) & +11.01 & +82\% & 1/41 & +8.40 & +2.61 \\
IMP & 95\% & 1000 & 2 & accuracy & +16.07 & +2.78 (0.35) & +13.28 & +83\% & 1/41 & +10.14 & +3.14 \\
 & & &  & loss & +15.03 & +2.43 (0.46) & +12.60 & +84\% & 1/41 & +9.41 & +3.20 \\
\addlinespace
IMP & 95\% & LR & 0 & accuracy & +18.71 & +0.24 (0.21) & +18.47 & +99\% & 1/41 & +0.59 & +17.87 \\
 & & &  & loss & +16.45 & +0.29 (0.21) & +16.16 & +98\% & 1/41 & -0.06 & +16.22 \\
IMP & 95\% & LR & 1 & accuracy & +13.26 & -0.16 (0.20) & +13.42 & +101\% & 1/41 & -0.37 & +13.79 \\
 & & &  & loss & +11.47 & -0.04 (0.20) & +11.51 & +100\% & 1/41 & -0.50 & +12.01 \\
IMP & 95\% & LR & 2 & accuracy & +18.76 & +0.29 (0.23) & +18.47 & +98\% & 1/41 & +0.13 & +18.33 \\
 & & &  & loss & +16.73 & +0.17 (0.26) & +16.56 & +99\% & 1/41 & +0.21 & +16.35 \\
\addlinespace
IMP & 98\% & 1000 & 0 & accuracy & +8.25 & +4.82 (0.47) & +3.42 & +42\% & 1/41 & +1.02 & +2.40 \\
 & & &  & loss & +9.55 & +5.71 (0.67) & +3.84 & +40\% & 1/41 & +0.80 & +3.04 \\
IMP & 98\% & 1000 & 1 & accuracy & +8.73 & +3.64 (0.36) & +5.09 & +58\% & 1/41 & +3.04 & +2.05 \\
 & & &  & loss & +11.28 & +4.17 (0.48) & +7.11 & +63\% & 1/41 & +4.53 & +2.58 \\
IMP & 98\% & 1000 & 2 & accuracy & +9.01 & +3.93 (0.35) & +5.08 & +56\% & 1/41 & +2.54 & +2.53 \\
 & & &  & loss & +9.58 & +4.83 (0.61) & +4.75 & +50\% & 1/41 & +2.06 & +2.68 \\
\bottomrule
\end{tabular}
\end{table}

\begin{table}[p]
\centering
\caption{Robustness to the number of draws, recomputed from the stored scores on 1000 random subsets of the matched draws (a), the null draws (b), or the rewired topologies (c), drawn without replacement (all draws: $K=50$ and $n=100$ on LeNet-300-100, $K=40$ and $n=40$ on CIFAR-10; rewired topologies: $T=30$ on LeNet-300-100 and $T=40$ on the connectomes). ``sig.'' counts the cases in which the placement test rejects with all draws, each case once over the two null families. A dash marks a budget not smaller than the full one, or a group with no significant case. Generated from the results files.}
\label{tab:app-draws}
\tablesize
\setlength{\tabcolsep}{4pt}
\par\medskip
\parbox{\linewidth}{\centering (a) Fewer matched draws: the mean share of the significant cases that still reject (none can at $K=10$, where the smallest p-value is $1/11$), and the range over $K$ of the median ratio of the spread of $\zwiring$ to its standard error from Corollary~\ref{cor:samplecomplexity}.}\par\smallskip
\begin{tabular}{@{}lrrrrrr@{}}
\toprule
group & sig. & $K=10$ & $K=20$ & $K=30$ & $K=40$ & ratio \\
\midrule
\multicolumn{7}{@{}l}{\emph{LeNet-300-100, MNIST}} \\
IMP @ 95 to 99\% & 18/18 & 0.0\% & 99.6\% & 99.7\% & 100.0\% & 0.98--1.00 \\
IMP @ 90\% & 4/6 & 0.0\% & 99.1\% & 99.6\% & 100.0\% & 0.99--1.00 \\
initialization-time methods @ 90 to 99\% & 12/96 & 0.0\% & 76.3\% & 69.0\% & 94.7\% & 0.99--0.99 \\
random pruning @ 90 to 99\% & 1/24 & 0.0\% & 100.0\% & 100.0\% & 100.0\% & 0.98--1.00 \\
\addlinespace
\multicolumn{7}{@{}l}{\emph{ResNet-20, CIFAR-10}} \\
rewound to initialization & 0/6 & -- & -- & -- & -- & 0.98--1.00 \\
rewound to iteration 1000 & 18/18 & 0.0\% & 99.6\% & 99.8\% & -- & 0.97--0.99 \\
learning-rate rewinding & 6/6 & 0.0\% & 100.0\% & 100.0\% & -- & 0.97--0.99 \\
\addlinespace
\multicolumn{7}{@{}l}{\emph{VGG-16, CIFAR-10}} \\
rewound to iteration 1000 & 6/6 & 0.0\% & 100.0\% & 100.0\% & -- & 0.98--0.99 \\
learning-rate rewinding & 6/6 & 0.0\% & 100.0\% & 100.0\% & -- & 0.99--0.99 \\
\bottomrule
\end{tabular}
\par\medskip
\parbox{\linewidth}{\centering (b) Fewer null draws: the median absolute change in $\zwiring$ / in $\znaive$ (top), and the mean share of wiring terms within two standard errors of zero (bottom).}\par\smallskip
\begin{tabular}{@{}lrrrrr@{}}
\toprule
group & $n=10$ & $n=20$ & $n=25$ & $n=30$ & $n=50$ \\
\midrule
\multicolumn{6}{@{}l}{\emph{LeNet-300-100, MNIST}} \\
IMP @ 95 to 99\% & 1.33 / 1.88 & 0.78 / 1.11 & 0.71 / 1.00 & 0.62 / 0.84 & 0.40 / 0.55 \\
IMP @ 90\% & 0.42 / 0.87 & 0.26 / 0.50 & 0.22 / 0.47 & 0.19 / 0.40 & 0.13 / 0.25 \\
initialization-time methods @ 90 to 99\% & 0.36 / 0.41 & 0.22 / 0.25 & 0.19 / 0.21 & 0.17 / 0.19 & 0.11 / 0.13 \\
random pruning @ 90 to 99\% & 0.23 / 0.26 & 0.15 / 0.16 & 0.12 / 0.13 & 0.11 / 0.11 & 0.07 / 0.07 \\
\addlinespace
\multicolumn{6}{@{}l}{\emph{ResNet-20, CIFAR-10}} \\
rewound to initialization & 0.27 / 0.32 & 0.16 / 0.18 & 0.12 / 0.13 & 0.08 / 0.10 & -- \\
rewound to iteration 1000 & 0.37 / 1.70 & 0.20 / 0.91 & 0.16 / 0.69 & 0.12 / 0.50 & -- \\
learning-rate rewinding & 0.21 / 2.38 & 0.11 / 1.30 & 0.09 / 0.96 & 0.06 / 0.73 & -- \\
\addlinespace
\multicolumn{6}{@{}l}{\emph{VGG-16, CIFAR-10}} \\
rewound to iteration 1000 & 0.21 / 1.06 & 0.11 / 0.58 & 0.09 / 0.42 & 0.07 / 0.34 & -- \\
learning-rate rewinding & 0.20 / 1.23 & 0.11 / 0.69 & 0.09 / 0.52 & 0.06 / 0.40 & -- \\
\midrule
\multicolumn{6}{@{}l}{\emph{LeNet-300-100, MNIST}} \\
IMP @ 95 to 99\% & 0\% & 0\% & 0\% & 0\% & 0\% \\
IMP @ 90\% & 0\% & 0\% & 0\% & 0\% & 0\% \\
initialization-time methods @ 90 to 99\% & 32\% & 29\% & 28\% & 28\% & 25\% \\
random pruning @ 90 to 99\% & 72\% & 68\% & 67\% & 67\% & 65\% \\
\addlinespace
\multicolumn{6}{@{}l}{\emph{ResNet-20, CIFAR-10}} \\
rewound to initialization & 8\% & 0\% & 0\% & 0\% & -- \\
rewound to iteration 1000 & 5\% & 0\% & 0\% & 0\% & -- \\
learning-rate rewinding & 94\% & 97\% & 98\% & 99\% & -- \\
\addlinespace
\multicolumn{6}{@{}l}{\emph{VGG-16, CIFAR-10}} \\
rewound to iteration 1000 & 87\% & 84\% & 83\% & 82\% & -- \\
learning-rate rewinding & 96\% & 99\% & 100\% & 100\% & -- \\
\bottomrule
\end{tabular}
\par\medskip
\parbox{\linewidth}{\centering (c) Fewer rewired topologies: over the entries of each group (both null families, and both readouts on LeNet-300-100), the smallest share of subsets in which the bound on $\zstar$ keeps its sign and in which it lies beyond the wiring term, among the subsets where it is finite, and the mean share of subsets where it is finite.}\par\smallskip
\begin{tabular}{@{}llrrrrr@{}}
\toprule
group & & $T=10$ & $T=15$ & $T=20$ & $T=25$ & $T=30$ \\
\midrule
LeNet-300-100, 4 pruning cells & keeps its sign & 100\% & 100\% & 100\% & 100\% & -- \\
 & beyond the wiring term & 73\% & 100\% & 100\% & 100\% & -- \\
 & finite & 100\% & 100\% & 100\% & 100\% & -- \\
connectomes, 5 graphs & keeps its sign & 100\% & 100\% & 100\% & 100\% & 100\% \\
 & beyond the wiring term & 100\% & 100\% & 100\% & 100\% & 100\% \\
 & finite & 98\% & 99\% & 99\% & 100\% & 100\% \\
\bottomrule
\end{tabular}
\end{table}

\begin{table}[p]
\centering
\caption{Case A at 50, 70 and 80\% sparsity, every cell, exactly paired family, accuracy readout, one block per seed. Columns within a block: $\znaive$, $\zwiring$, $\dw$, $\pplacement$. Generated from the results files.}
\label{tab:app-moderate-accuracy}
\scriptsize
\setlength{\tabcolsep}{3pt}
\begin{tabular}{lrrrrrrrrrrrr}
\toprule
cell & \multicolumn{4}{c}{seed 0} & \multicolumn{4}{c}{seed 1} & \multicolumn{4}{c}{seed 2} \\
\cmidrule(lr){2-5} \cmidrule(lr){6-9} \cmidrule(lr){10-13}
 & $\znaive$ & $\zwiring$ & $\dw$ & $p$ & $\znaive$ & $\zwiring$ & $\dw$ & $p$ & $\znaive$ & $\zwiring$ & $\dw$ & $p$ \\
\midrule
random @ 50\% & +0.10 & +0.16 & -0.06 & 1.000 & -1.66 & -0.18 & -1.47 & 0.196 & +0.58 & +0.00 & +0.58 & 0.608 \\
random @ 70\% & -1.04 & -0.03 & -1.00 & 0.412 & -1.96 & +0.04 & -2.00 & 0.059 & +1.22 & -0.25 & +1.47 & 0.235 \\
random @ 80\% & -1.19 & +0.10 & -1.29 & 0.137 & -1.04 & +0.14 & -1.19 & 0.216 & +0.26 & -0.28 & +0.54 & 0.569 \\
\addlinespace
magnitude @ 50\% & +0.87 & +0.44 & +0.43 & 0.667 & -2.05 & +0.03 & -2.08 & 0.059 & -2.74 & +0.26 & -3.00 & 1/51 \\
magnitude @ 70\% & -1.22 & +0.01 & -1.23 & 0.216 & -0.23 & +0.27 & -0.50 & 0.667 & -1.39 & +0.19 & -1.58 & 0.059 \\
magnitude @ 80\% & -1.29 & +0.16 & -1.46 & 0.157 & -1.47 & +0.36 & -1.83 & 0.157 & -0.41 & -0.24 & -0.17 & 0.902 \\
\addlinespace
SNIP @ 50\% & -0.09 & +0.14 & -0.23 & 0.882 & -2.81 & +0.57 & -3.38 & 1/51 & +1.12 & +0.29 & +0.83 & 0.608 \\
SNIP @ 70\% & -0.61 & +0.51 & -1.12 & 0.294 & -0.86 & +0.57 & -1.43 & 0.176 & -0.18 & +0.44 & -0.62 & 0.647 \\
SNIP @ 80\% & -1.07 & +0.70 & -1.77 & 0.098 & -1.64 & +0.79 & -2.43 & 0.039 & +0.70 & +0.77 & -0.07 & 1.000 \\
\addlinespace
GraSP @ 50\% & -6.84 & +0.01 & -6.84 & 1/51 & -5.72 & +0.16 & -5.88 & 1/51 & +0.50 & +0.07 & +0.43 & 0.804 \\
GraSP @ 70\% & -5.30 & +0.35 & -5.65 & 1/51 & -7.36 & +0.46 & -7.82 & 1/51 & -5.80 & +0.14 & -5.94 & 1/51 \\
GraSP @ 80\% & -4.55 & +0.68 & -5.23 & 1/51 & -7.65 & +0.09 & -7.75 & 1/51 & -4.71 & +0.31 & -5.02 & 1/51 \\
\addlinespace
SynFlow @ 50\% & -0.53 & +0.25 & -0.77 & 0.451 & -0.50 & +0.05 & -0.55 & 0.745 & -2.25 & +0.11 & -2.36 & 1/51 \\
SynFlow @ 70\% & -1.04 & -0.03 & -1.01 & 0.275 & -2.78 & -0.04 & -2.74 & 0.039 & -2.06 & -0.28 & -1.79 & 0.118 \\
SynFlow @ 80\% & -1.90 & +0.10 & -2.00 & 1/51 & -2.49 & -0.05 & -2.44 & 0.039 & -2.99 & -0.31 & -2.68 & 1/51 \\
\addlinespace
IMP @ 50\% & +0.99 & +0.13 & +0.86 & 0.431 & -2.93 & +0.16 & -3.09 & 1/51 & -1.91 & +0.12 & -2.03 & 0.059 \\
IMP @ 70\% & +1.95 & +0.46 & +1.50 & 0.216 & -0.68 & +0.39 & -1.07 & 0.314 & -0.86 & +0.44 & -1.30 & 0.137 \\
IMP @ 80\% & +2.19 & +0.67 & +1.52 & 0.059 & +2.08 & +0.81 & +1.27 & 0.196 & +0.96 & +0.91 & +0.05 & 1.000 \\
\bottomrule
\end{tabular}
\end{table}

\begin{table}[p]
\centering
\caption{Case A at 50, 70 and 80\% sparsity, every cell, exactly paired family, test cross-entropy readout, one block per seed. Columns within a block: $\znaive$, $\zwiring$, $\dw$, $\pplacement$. Generated from the results files.}
\label{tab:app-moderate-loss}
\scriptsize
\setlength{\tabcolsep}{3pt}
\begin{tabular}{lrrrrrrrrrrrr}
\toprule
cell & \multicolumn{4}{c}{seed 0} & \multicolumn{4}{c}{seed 1} & \multicolumn{4}{c}{seed 2} \\
\cmidrule(lr){2-5} \cmidrule(lr){6-9} \cmidrule(lr){10-13}
 & $\znaive$ & $\zwiring$ & $\dw$ & $p$ & $\znaive$ & $\zwiring$ & $\dw$ & $p$ & $\znaive$ & $\zwiring$ & $\dw$ & $p$ \\
\midrule
random @ 50\% & -0.22 & +0.06 & -0.28 & 0.725 & -1.35 & -0.18 & -1.17 & 0.353 & -0.85 & -0.02 & -0.83 & 0.412 \\
random @ 70\% & -0.54 & -0.14 & -0.40 & 0.804 & -2.24 & -0.06 & -2.18 & 0.118 & +0.63 & -0.28 & +0.91 & 0.255 \\
random @ 80\% & -0.95 & +0.15 & -1.11 & 0.353 & -0.94 & +0.03 & -0.97 & 0.451 & -1.68 & -0.19 & -1.49 & 0.137 \\
\addlinespace
magnitude @ 50\% & +0.32 & +0.23 & +0.08 & 0.902 & -2.48 & -0.05 & -2.44 & 0.039 & -3.38 & +0.26 & -3.64 & 1/51 \\
magnitude @ 70\% & -1.19 & -0.11 & -1.08 & 0.314 & -1.29 & +0.03 & -1.32 & 0.255 & -2.08 & +0.12 & -2.21 & 0.059 \\
magnitude @ 80\% & -1.10 & +0.02 & -1.12 & 0.294 & -1.56 & +0.20 & -1.76 & 0.078 & -0.45 & -0.03 & -0.42 & 0.667 \\
\addlinespace
SNIP @ 50\% & +0.24 & -0.34 & +0.58 & 0.529 & -1.64 & -0.23 & -1.41 & 0.216 & +0.28 & -0.68 & +0.96 & 0.392 \\
SNIP @ 70\% & -1.60 & -0.74 & -0.86 & 0.451 & -2.71 & -0.56 & -2.15 & 1/51 & +0.14 & -0.54 & +0.69 & 0.569 \\
SNIP @ 80\% & -1.22 & -0.73 & -0.49 & 0.510 & -3.15 & -0.67 & -2.48 & 1/51 & +0.89 & -1.00 & +1.89 & 0.157 \\
\addlinespace
GraSP @ 50\% & -14.84 & -0.16 & -14.69 & 1/51 & -8.89 & -0.01 & -8.88 & 1/51 & -2.89 & -0.07 & -2.82 & 1/51 \\
GraSP @ 70\% & -10.21 & -0.16 & -10.05 & 1/51 & -9.58 & +0.17 & -9.75 & 1/51 & -8.34 & -0.44 & -7.90 & 1/51 \\
GraSP @ 80\% & -5.21 & -0.16 & -5.04 & 1/51 & -9.14 & -0.68 & -8.46 & 1/51 & -6.53 & -0.40 & -6.13 & 1/51 \\
\addlinespace
SynFlow @ 50\% & +0.21 & -0.07 & +0.28 & 0.745 & -2.35 & -0.02 & -2.33 & 0.098 & -2.77 & +0.01 & -2.78 & 0.039 \\
SynFlow @ 70\% & -1.70 & -0.42 & -1.28 & 0.235 & -4.40 & -0.28 & -4.12 & 1/51 & -3.89 & -0.52 & -3.37 & 1/51 \\
SynFlow @ 80\% & -3.35 & -0.62 & -2.72 & 1/51 & -3.72 & -0.63 & -3.09 & 1/51 & -2.58 & -0.89 & -1.69 & 0.098 \\
\addlinespace
IMP @ 50\% & +1.26 & +0.27 & +1.00 & 0.373 & -1.57 & +0.08 & -1.65 & 0.157 & -0.66 & +0.14 & -0.80 & 0.451 \\
IMP @ 70\% & +2.59 & +0.61 & +1.97 & 0.078 & -0.29 & +0.59 & -0.88 & 0.353 & -0.09 & +0.71 & -0.80 & 0.412 \\
IMP @ 80\% & +3.26 & +0.81 & +2.45 & 1/51 & +1.05 & +0.88 & +0.17 & 0.843 & +0.61 & +0.85 & -0.23 & 0.765 \\
\bottomrule
\end{tabular}
\end{table}

\begin{table}[p]
\centering
\caption{Every VGG-16/CIFAR-10 cell: method, target sparsity, rewinding point (the iteration rewound to, or LR for learning-rate rewinding), seed, and under each readout the reported statistic, the wiring term with its standard error, the placement term, its share of the reported statistic, the exact placement test, and the ordered split. Exactly paired family throughout. Generated from the results files. The results file of each cell records the accelerator it was scored on.}
\label{tab:app-vgg-cells}
\scriptsize
\setlength{\tabcolsep}{4pt}
\begin{tabular}{lrrr l rrrrrrr}
\toprule
method & sparsity & rewinding point & seed & readout & $\znaive$ & $\zwiring$ (SE) & $\dw$ & share & $\pplacement$ & $\Delta_{\mathrm{mag}}$ & $\Delta_{\mathrm{sign}}$ \\
\midrule
IMP & 95\% & 1000 & 0 & accuracy & +9.24 & +0.67 (0.21) & +8.58 & +93\% & 1/41 & +3.29 & +5.28 \\
 & & &  & loss & +6.81 & +0.28 (0.21) & +6.54 & +96\% & 1/41 & +3.06 & +3.48 \\
IMP & 95\% & 1000 & 1 & accuracy & +6.89 & +0.25 (0.23) & +6.64 & +96\% & 1/41 & +1.90 & +4.74 \\
 & & &  & loss & +5.05 & -0.26 (0.23) & +5.30 & +105\% & 1/41 & +1.94 & +3.36 \\
IMP & 95\% & 1000 & 2 & accuracy & +7.73 & +0.33 (0.26) & +7.40 & +96\% & 1/41 & +1.99 & +5.41 \\
 & & &  & loss & +7.25 & +0.03 (0.24) & +7.22 & +100\% & 1/41 & +3.00 & +4.23 \\
\addlinespace
IMP & 95\% & LR & 0 & accuracy & +9.63 & -0.10 (0.25) & +9.73 & +101\% & 1/41 & -0.61 & +10.34 \\
 & & &  & loss & +11.30 & -0.14 (0.26) & +11.44 & +101\% & 1/41 & -0.21 & +11.65 \\
IMP & 95\% & LR & 1 & accuracy & +8.93 & -0.14 (0.21) & +9.07 & +102\% & 1/41 & -0.48 & +9.55 \\
 & & &  & loss & +7.33 & -0.04 (0.22) & +7.37 & +101\% & 1/41 & -0.32 & +7.69 \\
IMP & 95\% & LR & 2 & accuracy & +9.12 & +0.13 (0.23) & +8.99 & +99\% & 1/41 & +0.23 & +8.76 \\
 & & &  & loss & +7.76 & +0.20 (0.21) & +7.56 & +97\% & 1/41 & -0.32 & +7.88 \\
\bottomrule
\end{tabular}
\end{table}

\begin{table}[p]
\centering
\caption{Signs and magnitudes at iteration 1000, IMP at 95\% sparsity. (a) The weights each mask keeps, compared with their initial values, as ranges over seeds 0 to 2: their change relative to the initial norm, the share whose sign changed, the correlation of their magnitudes with the initial magnitudes, and their mean magnitude over the mean magnitude of the same layer and sign class, the weights the sign rule re-deals them from (at initialization in parentheses). VGG-16's weights at iteration 1000 are rebuilt from the training configuration, since its archives hold only the masks. (b) Test accuracy (\%) of ResNet-20's masks trained with each kept weight's sign from iteration 1000 and its magnitude from initialization, next to the real mask and the means of the sign-rule and matched draws. Generated from the results files.}
\label{tab:app-sign-mechanism}
\tablesize
\par\medskip
\parbox{\linewidth}{\centering (a) Kept weights at iteration 1000}\par\smallskip
\begin{tabular}{@{}lrrrr@{}}
\toprule
network & change & signs changed & magnitude correlation & magnitude over pool \\
\midrule
ResNet-20 & 0.83 to 0.86 & 19\% & 0.61 to 0.64 & 1.14 (1.01 to 1.02) \\
VGG-16 & 0.54 to 0.55 & 13\% & 0.80 & 1.02 to 1.03 (1.02) \\
\bottomrule
\end{tabular}
\par\medskip
\parbox{\linewidth}{\centering (b) ResNet-20, test accuracy (\%)}\par\smallskip
\begin{tabular}{@{}lrrrr@{}}
\toprule
seed & real mask & signs at 1000, initial magnitudes & sign-rule mean & matched mean \\
\midrule
0 & 87.53 & 85.27 & 85.40 & 84.56 \\
1 & 88.12 & 85.59 & 85.39 & 84.65 \\
2 & 88.14 & 84.82 & 85.44 & 84.61 \\
\bottomrule
\end{tabular}
\end{table}

Table~\ref{tab:app-cifar-cells} lists every ResNet-20 cell. With \(K=\CaseACifarNDraws{}\) matched draws, the smallest p-value the placement test can return is \(1/(K+1)\). At 95\% sparsity, all \CaseACifarAllSeedsAtFloor{} cases rewound to iteration \CaseACifarRewindSteps{} and all \CaseACifarLrrAllSeedsAtFloor{} cases with learning-rate rewinding reach this minimum, whereas none of the \CaseACifarRewindZeroAllSeedsRows{} cases rewound to initialization rejects. At this sparsity, the magnitude component exceeds
 the sign component in all \CaseACifarAllSeedsMagLedRows{} cases rewound to iteration \CaseACifarRewindSteps{} and in none of the cases with learning-rate rewinding, where the sign component ranges from \CaseACifarLrrAllSeedsSignLow{} to \CaseACifarLrrAllSeedsSignHigh{}. Because the split is ordered, the attribution of any interaction between sign and magnitude depends on that order. Table~\ref{tab:app-vgg-cells} lists every VGG-16 cell in the same form.

\paragraph{Signs and magnitudes at iteration \CaseACifarRewindSteps{}.} Rewound to iteration \CaseACifarRewindSteps{}, the magnitude component carries most of ResNet-20's placement term and less than half of VGG-16's. Table~\ref{tab:app-sign-mechanism} compares the weights each mask keeps at that point with their initial values. On ResNet-20 they have changed by \MechResnetChange{} of their initial norm, and their mean magnitude is \MechResnetPool{} times that of their layer and sign class, against \MechResnetPoolInit{} at initialization, so the mask keeps weights that grew during early training. On VGG-16 they have changed by \MechVggChange{}, their magnitudes correlate at \MechVggCorr{} with the initial ones, and their mean magnitude is \MechVggPool{} times that of their layer and sign class. Of the weights VGG-16 keeps, \MechVggWideShare{} lie in layers with a fan-in of \MechVggWideFanIns{}, which change by \MechVggWideChange{}. ResNet-20 has no layer with a fan-in above \MechResnetMaxFanIn{}. At a fan-in of \MechMatchFanIn{}, VGG-16's layers change by \MechVggFanInMatchChange{} and ResNet-20's by \MechResnetFanInMatchChange{}. Trained with each kept weight's sign from iteration \CaseACifarRewindSteps{} and its magnitude from initialization, ResNet-20's masks lose \MechTransplantDropLow{} to \MechTransplantDropHigh{} accuracy points and score within \MechTransplantGapSign{} points of the sign-rule mean at every seed. On ResNet-20 the magnitude component therefore comes from the magnitudes the kept weights acquired during the first \CaseACifarRewindSteps{} iterations. VGG-16's masks keep weights whose mean magnitude stays close to that of their layer and sign class, as at initialization, and the test was not run on VGG-16.

\section{Controls in prior work}
\label{app:survey}
Table~\ref{tab:survey} lists, for most of the studies discussed in Section~\ref{sec:related}, the rewiring rule, the weight rule on the null side, the fixed-topology surrogate, and the numbers of null draws and of weight-rule draws on the observed topology that it reports.

\begin{table}[!ht]
\centering
\caption{Controls that move weights, with their draw counts. \(n\) is the number of null draws and \(K\) the number of weight-rule draws on the fixed observed topology. N/A: no separate weight rule. NR: draws implied but not reported.}
\label{tab:survey}
\tablesize
\setlength{\tabcolsep}{3pt}
\renewcommand{\arraystretch}{0.9} %
\begin{tabular}{@{}L{0.14\columnwidth}L{0.12\columnwidth}L{0.19\columnwidth}L{0.23\columnwidth}L{0.13\columnwidth}L{0.11\columnwidth}@{}}
\toprule work & rewiring & null weights & fixed-topology surrogate & \(n\) & \(K\) \\
\midrule
\citet{frankle2021pruning} & mask shuffle & moved mask selects new values & observed-mask reinitialization & one shuffle per replicate implied & NR \\
\citet{su2020sanity} & mask rearrange & moved mask selects new values & kept weights shuffled within layer on the observed mask & one per trial, three trials & one per trial, three trials \\
\citet{frankle2019lottery} & none & N/A & observed-mask reinitialization & five ticket trials & three per ticket \\
\citet{zhou2019deconstructing} & none & N/A & observed-mask reshuffle & none & one per run \\
\citet{frankle2020early} & none & N/A & \(\theta_k\) permuted within layer on the IMP mask, also within sign & none & one per replicate, five replicates \\
\citet{suarez2021learning}\textsuperscript{a} & degree preserving & carried in reference implementation & no & 1,000 & N/A \\
\citet{suarez2024conn2res} & degree and density preserving & not stated & no & 500 & N/A \\
\citet{costi2025drosophila} & matched sparsity & random draws or observed multiset & random weights; shuffled observed weights & no topology count & NR \\
\citet{damicelli2022brain} & density, fixed \(k\), or full & uniform draws & random or rank-matched weights & 100 per condition & 100 \\
\citet{morra2023connectome} & none & N/A & nonzero weights permuted, or redrawn, on the fixed connectome & N/A & NR \\
\citet{milisav2025annealing} & degree swaps, then annealing & multiset permuted to match strengths & no & 10,000 & N/A \\
\citet{rubinov2011weight}\textsuperscript{a} & signed-degree switching & iteratively rank-matched to strengths & no & NR & N/A \\
\citet{ansmann2011constrained,ansmann2012surrogate} & none; complete graphs & shuffled weights or strength-preserving chain & fixed-topology permutation & 4,096 & 4,096 \\
\bottomrule
\multicolumn{6}{@{}L{\linewidth}@{}}{\textsuperscript{a}\,Entries for these works follow open preprints, bioRxiv 10.1101/2020.11.10.350876 and arXiv 1103.5112 respectively.}
\end{tabular}
\end{table}

\FloatBarrier

\section{Protocol}
\label{app:protocol}

\subsection{Case A}

\paragraph{Network and training.} LeNet-300-100 on MNIST, with the hyperparameters of the reference implementation of the paper under study \citep{frankle2020openlth}: stochastic gradient descent at learning rate 0.1 without momentum or weight decay, %
batches of 128, \CaseAEpochs{} epochs, Kaiming normal initialization. The test set is the standard 10,000 images. Accuracy and mean test cross-entropy are both recorded at the end of every run.

\paragraph{What varies and what does not.} A structure is a mask together with the weights under it. Biases, the batch-normalization parameters of the CIFAR-10 networks, and the order of the training data are drawn from two fixed random-number streams that are shared by the observed structure, every null draw, and every matched draw,
so that two runs on the same structure return the same score. Seeds 1 and 2 redraw the initial weights, which changes every method's mask as well as the weights, and each seed has its own cache, so no run is shared across seeds.

\paragraph{Pruning methods.} SNIP, GraSP and SynFlow follow the unified implementations of \citet{tanaka2020synflow}, which are the versions every benchmark runs and which differ from the original papers' prose in places; GraSP uses temperature 200 and keeps the largest scores, SynFlow is iterative and linearized in double precision. Random pruning is the control; magnitude pruning at initialization is counted with the initialization-time methods.
Iterative magnitude pruning removes a fifth of the surviving weights by trained magnitude at each round, rewinds the survivors to the initialization, and repeats; all four target sparsities from 90\% to 99\% come off one pruning path, and the list of targets is part of the schedule, because stopping on an intermediate target changes the densities the path visits. Every mask hits its target sparsity exactly. The cells at 50\%, 70\%, and 80\% sparsity come from a second run with its own pruning path and the same numbers of draws, the sign--magnitude split included; the denominator was not decomposed there.

\paragraph{Null families and draws.} The literal family shuffles each layer's mask and leaves
the weights in place; its matched side keeps the mask and permutes each layer's initial
weights. The exactly paired family permutes the weights on the null side as well, so both sides
run one rule. Each cell uses \CaseANNulls{} null draws per family and \CaseANDraws{} matched
draws, plus \CaseANDraws{} draws of the sign rule \(\omega_{\mathrm{sign}}\) for the sign--magnitude split. The
denominator decomposition was measured on \CaseAVarCells{} cells with \CaseAVarTopologies{} rewired topologies
and \CaseAVarDraws{} placements on each. Every scored run is cached by the content of the
structure and the training configuration, so a repeated or extended run retrains only what it
adds.

\paragraph{Execution.} Structures are trained in stacked groups, the whole cell as one tensor
per layer; the arithmetic is the same and the summation order differs, so the execution path and
group size are part of the cache key and a decomposition never mixes the two. A structure placed
at different positions in a group returns bit-identical scores, which a test enforces.

\paragraph{The CIFAR study.} ResNet-20 on CIFAR-10 uses the settings of the reference
implementation \citep{frankle2020openlth}: \CaseACifarEpochs{} epochs, learning rate 0.1, momentum %
0.9, weight decay $10^{-4}$, and learning-rate drops at epochs 80 and 120. IMP targets 90\%, 95\%, and 98\% sparsity. At 95\% it uses %
three rewinding points, which set the weights that the surviving connections carry:
the initialization, iteration \CaseACifarRewindSteps{} \citep{frankle2021pruning}, or the end of training under learning-rate rewinding \citep{renda2020comparing}. The cells at 90\% and 98\% sparsity use the rewinding point at iteration \CaseACifarRewindSteps{} and \CaseACifarNinetySeeds{} seeds each. At every rewinding point, the null draws shuffle the mask and permute the resulting weights, and the matched draws permute those weights on the observed mask. Rewound to the initialization or to iteration \CaseACifarRewindSteps{}, both act on whole layers. Under learning-rate rewinding the weights outside the previous pruning round's support are zero, so both act only within that support, and a null draw keeps a random subset of the previous round's survivors, as many as the mask keeps. The wiring term then measures whether it matters which survivors the last round removed. We use the exactly paired family, both readouts, \CaseACifarNNulls{} null draws, and \CaseACifarNDraws{} matched draws, over \CaseACifarSeeds{} seeds at each rewinding point. Each run is trained separately, and its cache key records the execution path. VGG-16 is the 16-layer network of the same implementation, with batch normalization, trained with the same settings. IMP targets 95\% sparsity with two rewinding points, iteration \CaseAVggRewindSteps{} and learning-rate rewinding, at \CaseAVggSeeds{} seeds each and with the same numbers of draws as ResNet-20.

\paragraph{Robustness to the number of draws.} Table~\ref{tab:app-draws} recomputes each pruning setting from its stored scores with fewer matched draws or fewer null draws, and the bound on \(\zstar\) with fewer rewired topologies, at every budget. With \(K=20\), \BudgetLenetImpHighKTwentySigKept{} of the significant IMP cases at 95 to 99\% sparsity on LeNet remain significant on average, and the spread of the wiring term matches its standard error from Corollary~\ref{cor:samplecomplexity}. With \(K=10\), no case can be significant, because the smallest p-value of the test is then \(1/11\). Halving the null draws changes the wiring term less than the reported statistic, and under learning-rate rewinding on ResNet-20 the wiring term stays within two standard errors of zero in \BudgetResnetLrrNTwentyWithinTwoSe{} of the subsets. With 15 of the rewired topologies, the bound on \(\zstar\) keeps its sign and lies beyond the wiring term in every subset where it is finite, for the \CaseAVarCells{} pruning cells of the denominator decomposition and the \CaseCValDegreeNGraphs{} connectomes of case B.

\subsection{Case B}

\paragraph{Graphs and score.} Five adult connectomes at the 83-region parcellation, streamline-count weighted, from the braingraph.org database \citep{kerepesi2017braingraph}, computed from Human Connectome Project data. The score is the negative normalized root-mean-square NARMA-10 error \citep{atiya2000new} of an echo-state reservoir built on the weighted graph, in the manner of \citet{suarez2021learning}, with spectral radius
0.95, leak rates in $[0.85, 1.0]$, input scale 0.1, %
washout 100, 2,000 samples, ridge regression output, every score a mean over five reservoir seeds and three input draws.

\paragraph{Null families and draws.} Both families rewire with Maslov--Sneppen swaps. The degree-preserving family assigns the observed weights to the rewired edges uniformly at random; the annealed family places them by simulated annealing onto the observed strength sequence \citep{milisav2025annealing}. \CaseCNNulls{} null draws and \CaseCNDraws{} matched draws per graph and family for the numerator; \CaseCTopologies{} rewired topologies with \CaseCVarianceDraws{} placements each for the denominator.

\paragraph{Cohort, memory capacity, and searches.} The cohort of \CaseCCohortNarmaDegreeNGraphs{} adult connectomes consists of the \CaseCValDegreeNGraphs{} graphs above and graphs drawn with a fixed seed from the same release, with the same parcellation, streamline-count weights, and numbers of draws. Memory capacity drives the same reservoir with inputs drawn uniformly from \([-1,1]\). For each delay \(\tau\) from 1 to twice the number of nodes, a ridge regression on the reservoir state reconstructs the input \(\tau\) steps earlier. The regression is fit on the first half of the samples after the washout, and its squared correlation with the input on the second half, minus the squared correlation with a permuted copy of the input and clipped at zero, is summed over delays. The score is the mean over the same five reservoir seeds and three input draws as for NARMA-10. Each search proposes \CaseCSearchNarmaBudget{} moves and keeps a move when it raises the score. The placement search swaps the weights of two edges, which is the move of the degree-preserving family's weight rule. The wiring search applies one double-edge swap, which is the move of the rewiring rule, and each new edge takes the weight of the edge it replaces. The best structure of each search and the observed connectome are scored again on five reservoir seeds and three input draws that the search did not use, and each gain is divided by that graph's \(\widehat{\sigma}_{\mathrm{split}}\) under the degree-preserving family.

\section{Standard errors and the variance bound}
\label{app:estimators}

\paragraph{The bound in practice.} The bound \(\zwiring\,\widehat{\sigma}_{\mathrm{split}}/U_R\) of Section~\ref{sec:statements} has the sign of \(\zwiring\), because \(\zstar\) and \(\zwiring\) share their numerator.

\paragraph{The two approximations.} Equation~\ref{eq:variance-upper} rests on two approximations. The \(T\) topology means are treated as normal, which averaging \(J\) placements gives for their placement noise and which is assumed for the topology effects, and the pooled within-topology variance is treated as known, since it has \(T(J-1)\) degrees of freedom. The limit is zero only when the variance of the topology means falls in the lowest five percent of its distribution under zero rewiring variance. In simulations at both designs, with normal scores and the placement variance estimated rather than known, the coverage of the limit matched its nominal level within simulation error. The bound treats the numerator as known.

\paragraph{The full standard error of the wiring term.} The matched-draw component is the whole error only when \(\mu\)
and \(\sigma\) are known. Both are estimated from the \(n\) null scores, and to first order the
delta method adds three terms: \(1/n\) from the null mean, \(\zwiring^{2}(\kappa-1)/(4n)\) from the
null standard deviation, where \(\kappa\) is the kurtosis of the null scores, and \(\zwiring\gamma/n\)
from their covariance, where \(\gamma\) is their skewness. Altogether,
\begin{align}
  \operatorname{Var}[\widehat{\zwiring}]
  &\approx \frac{\operatorname{Var}_{\omega}[s(\omega(A))]}{\sigma^{2}K}
   + \frac{1 + \zwiring\gamma + \zwiring^{2}(\kappa-1)/4}{n},
  \label{eq:full-se}
\end{align}
which for normal null scores reduces to \(1/n + \zwiring^{2}/(2n)\) in the second term. The
standard errors of \(\zwiring\) in Section~\ref{sec:results} are the square root of
Equation~\ref{eq:full-se}, evaluated with the sample moments of the null scores. Because the
terms from the null grow with \(\zwiring^{2}\), the matched-draw component alone understates the
error when \(\zwiring\) is large.

\end{document}